\documentclass{article}
\usepackage{iclr2027_conference,times}
\usepackage{amsmath,amsfonts,bm}

\def\eqref#1{equation~\ref{#1}}
\def\1{\bm{1}}

\def\vtheta{{\bm{\theta}}}

\def\vx{{\bm{x}}}

\DeclareMathAlphabet{\mathsfit}{\encodingdefault}{\sfdefault}{m}{sl}
\SetMathAlphabet{\mathsfit}{bold}{\encodingdefault}{\sfdefault}{bx}{n}

\usepackage{hyperref}
\usepackage{url}
\usepackage{graphicx}
\usepackage{booktabs}
\usepackage{amsmath}
\usepackage{amssymb}
\usepackage{subcaption}
\usepackage{xcolor}
\usepackage{colortbl}
\usepackage{wrapfig}

\newcommand{\defeq}{\mathrel{:=}}
\newcommand{\myparagraph}[1]{\vspace{0.15em}\noindent\textbf{#1}}
\newcommand{\BLR}{\texttt{BLR}}
\newcommand{\route}{r}
\newcommand{\Rrec}{\mathcal{R}}

\newcommand{\appwide}{0.283618\textwidth}
\newcommand{\appnarrow}{0.216382\textwidth}

\definecolor{avgrowgray}{gray}{0.90}
\newcommand{\avgrow}{\rowcolor{avgrowgray}}

\title{Latent Depth Recursion Reveals Post-Training Dynamics in Multimodal LLMs}
\author{\textbf{Sanghwan Kim}$^{1,2,3*}$ \quad \textbf{Kristiyan Sakalyan}$^{1,2,3*}$ \quad \textbf{Leo Schwinn}$^{1,3}$ \\
\textbf{Quentin Bouniot}$^{4}$ \quad \textbf{Zeynep Akata}$^{1,2,3}$ \\[0.5em]
\normalfont\small $^{1}$Technical University of Munich \quad $^{2}$Munich Center for Machine Learning (MCML) \\
\normalfont\small $^{3}$Helmholtz Munich \quad $^{4}$LTCI, T\'el\'ecom Paris, Institut Polytechnique de Paris, France}

\iclrfinalcopy
\makeatletter
\@ifundefined{lhead}{}{\AtBeginDocument{\lhead{Preprint}}}
\makeatother

\begin{document}

\maketitle
{\renewcommand{\thefootnote}{}\footnotetext{$^{*}$Equal contribution}}

\begin{abstract}
Recent work has shown that frozen large language models (LLMs) can correct their own predictions
by re-executing a block of their own layers.
Prior methods exploit this recursive structure at inference time, either by
searching for the right block to repeat or by training a router to select one.
These evaluations target pretrained or instruction-tuned LLMs, whereas deployed models undergo a longer training pipeline that adds multimodal continual pretraining, supervised fine-tuning, and reinforcement learning.
We investigate whether the recursive structure that these methods rely on survives this pipeline.
We measure a recursion budget, the fraction of instances that the default forward pass gets wrong but some recursion route gets right, by exhaustively evaluating every route in a small, closed recursion family.
Tracking it across the training stages of several LLM and multimodal LLM
(MLLM) families, we find that the budget is large in pretrained models and
shrinks along the pipeline, and what remains becomes harder to reach.
Test-time routing methods that improve the pretrained LLM give little
or no gain after post-training.
One reason is that post-training has already internalized part of the recursive structure into the default forward pass. On instances it newly solves, we find its hidden-state updates align with the best recursion route more than with null routes.
Instead of recovering recursion at test time, we thus propose recursion-aware
post-training, which adds a fixed per-category recursion route to the
training forward pass as an inductive bias.
At the same parameter count, it outperforms standard GSPO in reasoning and perception categories, though it requires one model per category and the
category at inference.
\end{abstract}

\section{Introduction}
\label{sec:intro}

Re-executing a contiguous block of layers in a frozen large language model
(LLM) can turn an incorrect answer into a correct one, without requiring new parameters
or extra output
tokens~\citep{li2025skiploopit,lys2026innerloop,chen2026training}.
Several methods exploit this latent recursive structure at inference time,
either by searching for the right block to repeat~\citep{chen2026training} or
by training a router to select one~\citep{heakl2026drllm,li2025skiploopit},
and report large accuracy gains on LLMs.

These evaluations target pretrained or instruction-tuned LLMs, whereas models in practice go through a longer training pipeline of multimodal continual pretraining, supervised
fine-tuning (SFT), and reinforcement learning (RL), which we collectively call post-training.
This gap matters because recursion and post-training may act on the same
instances.
Concretely, recursion reaches correct answers by changing the computation with the weights
fixed, while post-training changes the weights so that the default forward
pass answers better.
If post-training already fixes the same instances that recursion fixes, it likely \emph{internalizes} the recursive structure, and answers that once needed a
repeated block become default answers.
We therefore ask whether the recursive structure survives the full
post-training pipeline or has already been absorbed into the default forward
pass.

We measure this structure as the \emph{recursion budget}, the fraction of
instances that the default forward pass gets wrong but at least one route of a
small, closed recursion family gets right.
Each route repeats one contiguous block once, so we can run every route on
every instance and track the budget exactly across checkpoints.
We study multimodal LLMs (MLLMs) because they sit at the end of the post-training pipeline and their benchmarks span perception, reasoning, and
knowledge.

\begin{figure}[tbp]
\centering
\includegraphics[width=\textwidth]{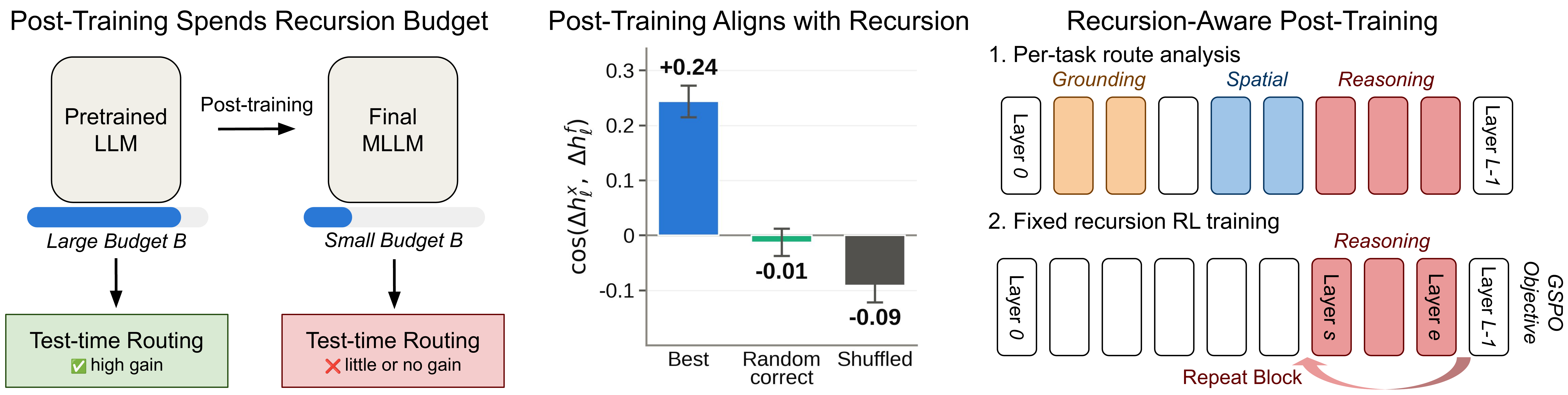}
\vspace{-1em}
\caption{\textbf{Left:} Post-training spends the recursion budget.
A pretrained LLM holds a large budget $B$ that test-time routing can exploit,
while the fully post-trained MLLM holds only a small and harder-to-reach budget, so routing has
little left to gain.
\textbf{Middle:} On instances that post-training newly learns, its hidden-state update aligns with the shift from the best recursion route, but not with the shift from another correct route or a shuffled route.
\textbf{Right:} We propose recursion-aware post-training. Per-task route analysis finds the most useful route for each
task, and the selected route is applied as a fixed loop during GSPO
training with no extra parameter.}
\label{fig:teaser}
\vspace{-1em}
\end{figure}

We find that post-training draws down this budget.
Along released training checkpoints, the budget falls from the pretrained model to the final MLLM, most sharply during instruction tuning and multimodal adaptation
(Figure~\ref{fig:teaser}, Left).
Although the budget shrinks, it does not vanish.
Across $21$ checkpoints from $8$ MLLM families, the instance-level oracle,
which picks the best route per instance, still gains $+23.5$ to $+60.2$ points
over the default path.
However, no fixed route gains more than $+2.7$ points, even when chosen with
the test labels, so the remaining budget is overwhelmingly instance-specific. We call an instance \emph{out of reach} when neither the default forward pass
nor any route answers it correctly.
In the RL stages we measure, RL never turns an out-of-reach instance into a
correct one, whereas SFT can.
This agrees with studies finding that RL mainly sharpens what a model can
already solve~\citep{chen2026does,matsutani2026rl}; prolonged or task-targeted RL may go
further~\citep{liu2025prorl,shen2026does}, but our claim is limited to standard RL
stages on general benchmarks.

We then ask whether post-training moves the model toward what recursion provided. On instances that a transition newly answers correctly, we compare the hidden-state update from post-training with the shift from the best recursion route at the earlier checkpoint. Another correct route and a shuffled route serve as null controls. Post-training aligns with the best recursion route more than with either null (Figure~\ref{fig:teaser}, Middle). This suggests that post-training partly internalizes the recursive structure of the best route into the default forward pass.

These results predict that test-time routing helps less as training proceeds.
Three prior methods~\citep{chen2026training,li2025skiploopit,heakl2026drllm} indeed give
little or no gain after post-training
(\S\ref{sec:limitation_and_recur_finetuning}).
Test-time methods must find a helpful route for each instance without changing the model weights, which is hard
when such routes are rare, but training can instead directly teach the model to
benefit from a fixed route.
We therefore propose \emph{recursion-aware post-training}, which adds a fixed
per-category recursion route, chosen from a utility map on a small training
subset, to the training forward pass (Figure~\ref{fig:teaser}, Right).
It uses the same trainable parameters as standard fine-tuning at $1.06$ to
$1.23\times$ the step time.
Trained as one model per category, it outperforms standard GSPO in $5$
of $6$ task categories with InternVL3.5-2B~\citep{wang2025internvl35}, mainly on reasoning and perception
categories, though it needs the category at inference.

Our contributions are as follows.
(1)~We measure a recursion budget exactly, by running every route of a
small, closed family on every instance, and show that it largely coincides
with best-of-N headroom while locating that headroom in depth.
(2)~We find that this budget shrinks and becomes harder to reach across
training stages, so that test-time routing helps before post-training but not
after, and that the released RL stages never solve an out-of-reach instance.
(3)~We show that post-training partly internalizes the recursive structure: on newly learned instances, its hidden-state updates align with the best recursion route more than with null routes.
(4)~We propose recursion-aware post-training, which trains per-category
specialist models through a fixed recursion route and outperforms standard
GSPO in most categories.

\section{Preliminaries}
\label{sec:prelim}

\myparagraph{Routes and the recursion family.}
Let $M_{\vtheta}$ be a frozen MLLM with a vision encoder, an MLP connector,
and an LLM backbone of $L$ layers.
We index layers from $0$, so the backbone layers are $0,\ldots,L{-}1$.
This 0-based convention is used for every route, table, and figure in the paper.
A \emph{route} is an ordered sequence of LLM layer indices that defines a
forward pass, and $\route_0 = (0,\ldots,L{-}1)$ is the default forward pass.
For $0 \le s \le e \le L{-}1$, the \emph{recursion route}
\begin{equation}
\route_{s,e} \;\defeq\; \bigl(0,\ldots,e,\;
  \underbrace{s,\ldots,e}_{\text{repeated block}},\;
  e{+}1,\ldots,L{-}1\bigr)
\end{equation}
re-executes layers $[s,e]$ once before continuing to layer $e{+}1$.
The full \emph{recursion family} is
\begin{equation}
\Rrec \;\defeq\; \{\route_0\} \cup
  \bigl\{\route_{s,e} : 0 \le s \le e \le L{-}1\bigr\},
\qquad |\Rrec| = \tfrac{L(L+1)}{2}+1.
\end{equation}
This extends the block-level recursion (\BLR{}) family of
\citet{sakalyanblock}.
Their family requires $s < e$, while ours also includes single-layer routes
($s = e$).
Any non-default route leaves the weights unchanged and gives a forward pass
with $L{+}(e{-}s{+}1)$ effective layers.
Because $|\Rrec|=O(L^2)$, we run every route on every evaluation instance
exactly, with no search or sampling that prior methods
require~\citep{li2025skiploopit,heakl2026drllm}.

\myparagraph{Instance categories and the recursion budget.}
Fix a checkpoint $\vtheta$ and dataset $\mathcal{D}$, and let
$\mathrm{acc}(\vx,\route)\in\{0,1\}$ record whether route $\route$ answers
instance $\vx$ correctly.
Every instance falls into exactly one of three categories.
It is \emph{always-correct} if $\mathrm{acc}(\vx,\route_0)=1$,
\emph{in budget} if $\mathrm{acc}(\vx,\route_0)=0$ and some
$\route\ne\route_0$ in $\Rrec$ has $\mathrm{acc}(\vx,\route)=1$, and
\emph{out of reach} if $\mathrm{acc}(\vx,\route)=0$ for every
$\route\in\Rrec$.
The \emph{recursion budget} is the fraction of in-budget instances,
\begin{equation}
B \;\defeq\;
  \frac{\bigl|\{\vx\in\mathcal{D}:
         \vx\text{ is in budget}\}\bigr|}{|\mathcal{D}|}.
\end{equation}
$B$ is the main quantity we track across training stages
(\S\ref{sec:dynamics}).
It is the largest accuracy gain any route-selection method could reach with
perfect per-instance knowledge.
We also track how instances move between the three categories across
consecutive checkpoints, with a focus on whether the
out-of-reach\,$\to$\,always-correct transition ever happens at a given
post-training stage.

An in-budget instance may have several correct routes.
We define its \emph{best recursion route} as the correct route in $\Rrec$ with
the highest average log-likelihood of the ground-truth answer tokens.
We use this route in the analyses of \S\ref{sec:where}.

\myparagraph{Recursion fix density.}
$B$ counts how many instances some route can rescue.
It does not say how easily a method without ground-truth labels can find such
a route.
We measure that accessibility with the \emph{recursion fix density},
\begin{equation}
\rho_{\mathrm{fix}} \;\defeq\;
  \mathop{\mathbb{E}}_{\vx\,:\,\mathrm{acc}(\vx,\route_0)=0}\;
  \frac{\bigl|\{\route\ne\route_0:
         \mathrm{acc}(\vx,\route)=1\}\bigr|}{|\Rrec|-1},
\end{equation}
the average fraction of non-default routes that fix an instance the default
route gets wrong.
A high $\rho_{\mathrm{fix}}$ gives a router a strong training signal.
A low $\rho_{\mathrm{fix}}$ means helpful routes are sparse, so a non-default
route is unlikely to fix the error and may instead break generation.

\myparagraph{Instance-level and task-level oracles.}
Two oracles bound the accuracy reachable within $\Rrec$.
The \emph{task-level oracle}
\begin{equation}
\mathrm{Oracle}_{\mathrm{task}} \;\defeq\;
  \max_{\route\,\ne\,\route_0}\;
  \frac{1}{|\mathcal{D}|}\sum_{\vx\in\mathcal{D}}
  \mathrm{acc}(\vx,\route)
\end{equation}
is the best accuracy of any single non-default route applied to all instances.
We exclude $\route_0$, so $\mathrm{Oracle}_{\mathrm{task}}$ can fall below
baseline.
The \emph{instance-level oracle}
\begin{equation}
\mathrm{Oracle}_{\mathrm{inst}} \;\defeq\;
  \frac{1}{|\mathcal{D}|}\sum_{\vx\in\mathcal{D}}
  \max_{\route\in\Rrec}\,\mathrm{acc}(\vx,\route)
\end{equation}
is the accuracy of picking the best route per instance.
It satisfies
$\mathrm{Oracle}_{\mathrm{inst}} =
  \frac{1}{|\mathcal{D}|}\sum_{\vx}\mathrm{acc}(\vx,\route_0) + B$,
so the oracle gap is exactly the budget.
The difference
$\mathrm{Oracle}_{\mathrm{inst}} - \mathrm{Oracle}_{\mathrm{task}}$
is how much a single global route gives up relative to per-instance selection.

\myparagraph{Decoding and scoring.}
We decode every route on every instance greedily with a $32$-token budget,
raised to $512$ tokens for MIA-Bench~\citep{qian2024miabench}.
A rule-based gibberish detector runs before scoring so that malformed strings
cannot accidentally match a correct answer.
Full details are in Appendix~\ref{app:scoring}.

\myparagraph{Models and benchmarks.}
We analyze $21$ checkpoints across $8$ MLLM families
(LLaVA-OneVision~\citep{li2024llava},
LLaVA-OneVision-1.5~\citep{an2025llava},
Qwen2.5-VL~\citep{qwen2025vl72b},
Qwen3-VL~\citep{bai2025qwen3},
InternVL3~\citep{zhu2025internvl3},
InternVL3.5~\citep{wang2025internvl35},
Phi-4-Multimodal~\citep{abouelenin2025phi},
Gemma~3~\citep{gemma2025gemma3}) at scales from $0.5$B to $27$B.
For the post-training dynamics analysis
(\S\ref{sec:dynamics} and \S\ref{sec:where}), we use the publicly released
intermediate checkpoints of the Qwen3 LLM and InternVL3.5
families, which span the full pipeline from LLM pretraining through MLLM RL\@.
Our primary benchmarks are
MMStar~\citep{chen2024mmstar} ($1{,}500$ image instances spanning perception,
reasoning, and knowledge) and
ARC-Challenge~\citep{clark2018think} ($1{,}172$ text-only multiple-choice
science questions), both small enough for exhaustive route evaluation.
We also report on
Video-MME~\citep{fu2025videomme},
EgoSchema~\citep{mangalam2023egoschema}, and
MIA-Bench~\citep{qian2024miabench}
to confirm generalization
(Appendix~\ref{app:models}).

\begin{figure}[tbp]
\centering
\includegraphics[width=\textwidth]{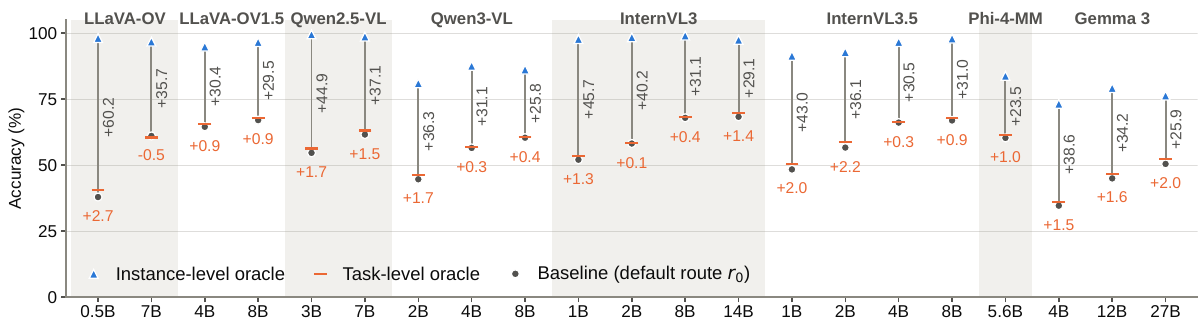}
\includegraphics[width=\textwidth]{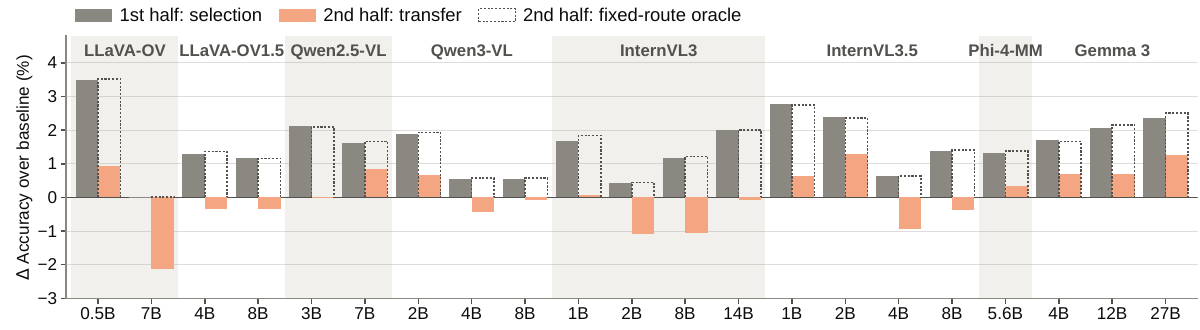}
\vspace{-1.5em}
\caption{\textbf{The recursion budget is universal, but fixed selection cannot
reach it.}
\textbf{Top:} Instance-level and task-level oracle accuracy on MMStar across
$21$ checkpoints from $8$ families ($0.5$B to $27$B).
Numbers above each bar are the oracle gains over baseline.
\textbf{Bottom:} A split-half test of transfer.
We select the best fixed route on one half of MMStar (selection) and apply it
to the other half (transfer). Dashed outlines mark the second half's own best fixed route (fixed-route oracle).
}
\label{fig:universal_but_inaccessible}
\vspace{-1em}
\end{figure}

\section{The Recursion Budget Is Universal, but Inaccessible}
\label{sec:budget}

\myparagraph{The budget exists in every model we check.}
Figure~\ref{fig:universal_but_inaccessible}~(Top) evaluates both oracles on
MMStar across all $21$ checkpoints.
The instance-level oracle gain, which equals $B$ by construction, ranges from
$+23.5$ to $+60.2$ points.
Even after several rounds of post-training, between a quarter and more than
half of all instances can be answered correctly by some route in $\Rrec$ while
the default route fails.
The ordering
baseline${}\,<\,{}$$\mathrm{Oracle}_\mathrm{task}$${}\,<\,{}$$\mathrm{Oracle}_\mathrm{inst}$
holds on every checkpoint except one (LLaVA-OV 7B).
The same pattern appears on video and free-form generation benchmarks
(Appendix~\ref{app:videoif}).
At matched cardinality $N = |\Rrec|$, best-of-$N$ temperature sampling reaches
comparable gains (Appendix~\ref{app:oracle-controls}), so the recursion and the sampling oracle likely measure the same budget: the instances the model can
get right by some process but not by default.
A larger Monte Carlo route family at matched cardinality reaches a comparable
oracle too, so our small family does not understate it.

\myparagraph{No fixed route can fully capture this budget.}
The task-level oracle gains only $-0.5$ to $+2.7$ points over baseline.
The $24$ to $60$ point gap between the two oracles means that useful routes are
overwhelmingly instance-specific.
To test this directly, we split MMStar into two equal halves, select the best
fixed route on the first half, and apply it to the second.
Figure~\ref{fig:universal_but_inaccessible}~(Bottom) shows that this route
either hurts or has no effect on $10$ of $21$ checkpoints.
Because a route chosen on one set of instances does not transfer to another,
the budget cannot be reached by committing to a route in advance.
This already suggests that test-time routing, which must choose a route without
per-instance ground truth, will find little to exploit here, and it motivates
the training-time method we develop in \S\ref{sec:limitation_and_recur_finetuning}.

\myparagraph{Summary.}
The recursion budget is universal across different models, yet it resists fixed-route
selection.
The next three sections ask what post-training does to this budget
(\S\ref{sec:dynamics}), whether it internalizes the recursive structure
(\S\ref{sec:where}), and whether any method can put what remains to practical
use (\S\ref{sec:limitation_and_recur_finetuning}).

\section{Post-Training Draws Down the Recursion Budget}
\label{sec:dynamics}

Is the recursion budget $B$ a fixed property of an architecture, or does
post-training reduce it?
We answer this with the released intermediate checkpoints of Qwen3
(pretrained, instruct) and InternVL3.5 (pretrained, instruct,
MPO~\citep{wang2024mpo}, GSPO~\citep{zheng2025gspo}).
InternVL3.5 builds on the Qwen3 LLM backbone, so together these families span
the full pipeline from LLM pretraining to the final MLLM RL stage.

\begin{figure}[tbp]
\centering
\begin{subfigure}{0.48\textwidth}
    \centering
    \includegraphics[width=\textwidth]{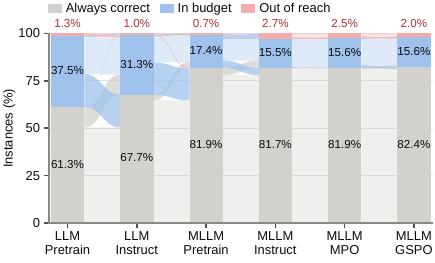}
\end{subfigure}
\begin{subfigure}{0.48\textwidth}
    \centering
    \includegraphics[width=\textwidth]{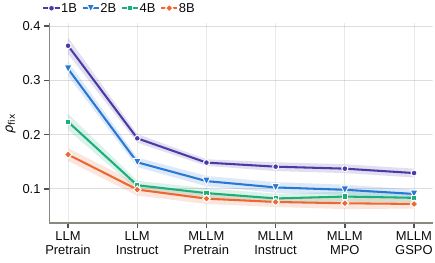}
\end{subfigure}
\caption{\textbf{Post-training draws down the recursion budget.}
Results on ARC-Challenge along the Qwen3-1.7B$\,\to\,$InternVL3.5-2B checkpoints.
\textbf{Left:} The three instance categories across training stages.
\textbf{Right:} $\rho_\mathrm{fix}$ across the same stages, one line per model
scale.}
\vspace{-1em}
\label{fig:post_training}
\end{figure}

\begin{wrapfigure}{r}{0.5\textwidth}
  \centering
  \vspace{-1em}
  \includegraphics[width=0.48\textwidth]{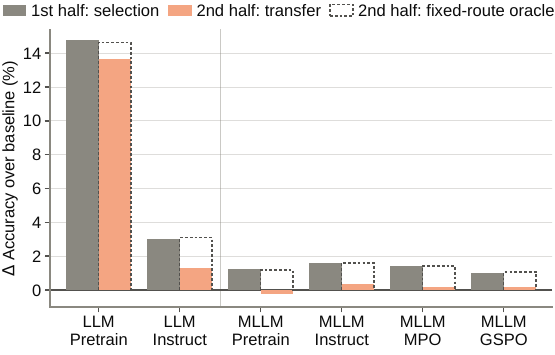}
  \caption{\textbf{Split-half transfer collapses after post-training.}
  We select the best fixed route on one half of ARC-Challenge and apply it to
  the other, along the Qwen3-1.7B$\,\to\,$InternVL3.5-2B checkpoints.}
  \label{fig:finetuning_transfer}
  \vspace{-2em}
\end{wrapfigure}

\myparagraph{The budget decreases with each training stage.}
We assign every instance at every checkpoint to one of the three categories
from \S\ref{sec:prelim} and count transitions between consecutive checkpoints.
Figure~\ref{fig:post_training}~(Left) shows the Qwen3-1.7B and InternVL3.5-2B
series on ARC-Challenge.
The budget $B$ (blue) generally drops across transitions.
The largest drops come at LLM instruction tuning (LLM Pretrain$\to$LLM
Instruct) and multimodal adaptation (LLM Instruct$\to$MLLM Pretrain), where the
in-budget fraction falls from $37.5\%$ to $17.4\%$.
Across the MLLM stages it then holds near $15.5\%$, most likely because those
stages train on multimodal data rather than the text-only format of
ARC-Challenge.
The same pattern holds on MMStar across the InternVL3 and InternVL3.5
checkpoints (Appendix~\ref{app:transitions}).

\myparagraph{The RL stages stay within the recursion family's reach.}
The full transition matrices on both benchmarks (Appendix~\ref{app:transitions})
show a striking asymmetry.
Under every RL transition we measure (Instruct$\to$MPO, MPO$\to$GSPO), the
out-of-reach$\,\to\,$always-correct count is exactly zero.
On MMStar, SFT (Pretrain$\to$Instruct) faces no such limit, because it imitates teacher
answers directly, and its out-of-reach$\,\to\,$always-correct flow is nonzero.
This split agrees with sampling-based studies~\citep{chen2026does,matsutani2026rl},
where RL sharpens the correct outputs a model already produces without
enlarging the set it can solve; here the reachable set is enumerated exactly through depth routes rather than sampled.

\myparagraph{The remaining budget becomes harder to exploit.}
Figure~\ref{fig:post_training}~(Right) tracks $\rho_\mathrm{fix}$ from LLM
Pretrain to the final MLLM stage.
Recall that $\rho_\mathrm{fix}$ measures how easy the budget is to reach.
Fix density falls at every scale in both families, with one exception at
Instruct$\to$MPO at 4B.
Post-training therefore does two things at once, reducing how many instances
are in budget and making the rest harder to reach.
This is why prior test-time routers, evaluated on pretrained or lightly fine-tuned
LLMs where $\rho_\mathrm{fix}$ is high, lose their edge on fully post-trained
MLLMs where $\rho_\mathrm{fix}$ is $2$ to $3.5\times$ lower (\S\ref{sec:limitation_and_recur_finetuning}).

Figure~\ref{fig:finetuning_transfer} adds a complementary test, the split-half
transfer of \S\ref{sec:budget} repeated across all stages.
At LLM pretraining the first-half route transfers almost perfectly, then
degrades and disappears by the MLLM stages, in line with the falling
$\rho_\mathrm{fix}$.
Appendix~\ref{app:cka} adds a representation-level view: mean pairwise
inter-layer CKA generally falls with post-training, so layers grow more distinct and
random routes are less likely to help.

\myparagraph{Summary.}
Post-training lowers both the size of the recursion budget and the
accessibility of the instances left in it.
This establishes \emph{that} post-training draws down the budget, but not
\emph{how}, which \S\ref{sec:where} examines.

\section{Post-Training Aligns with the Best Recursion Route}
\label{sec:where}

\S\ref{sec:dynamics} leaves open how post-training draws down the budget: it could fix in-budget instances through changes of its own, or move the default forward pass toward what recursion was providing. A plain comparison with a correct recursion route cannot tell these apart, because any change that turns a wrong answer into a correct one moves the output toward that answer, so the two would align in output space even with nothing else in common. We call this \emph{shared error correction} and design the comparison below to look past it.

\textbf{Setup.} For a post-training transition, the \emph{target set} holds the instances that move from in budget to always correct, i.e., the instances the transition newly learns. For each target instance we take three routes at the earlier checkpoint: the \emph{best route} (\S\ref{sec:prelim}); a \emph{random correct route}, drawn uniformly from the instance's other correct routes, which fixes the same error but is not the best route; and a \emph{shuffled route}, the best route of another, randomly paired target instance, which gives the alignment expected from re-executing a block not chosen for the instance. If shared error correction were the whole story, the best and random correct routes would align with post-training to a similar degree, since both fix the instance.

\textbf{Measures.} Let $\bm{s}_\ell$ and $\bm{f}_\ell$ be the LM-head logits at layer $\ell$ under the default route of the earlier and later checkpoint, and let $\bm{x}_\ell$ be those under a recursion route at the earlier checkpoint (at the second pass for repeated layers). We measure $\cos(\Delta\bm{x}_\ell, \Delta\bm{f}_\ell)$ with $\Delta\bm{x}_\ell = \bm{x}_\ell - \bm{s}_\ell$ and $\Delta\bm{f}_\ell = \bm{f}_\ell - \bm{s}_\ell$. MMStar answers are option letters and both routes answer correctly, so both shifts favor the correct option at the output. We therefore also compute the cosine with all option tokens removed from the vocabulary, written $\cos(\Delta\bm{x}_\ell, \Delta\bm{f}_\ell)_{\setminus\mathrm{opt}}$. It asks whether the two updates also agree on the rest of the output distribution. In representation space we measure $\cos(\Delta\bm{h}^{x}_\ell, \Delta\bm{h}^{f}_\ell)$, where $\Delta\bm{h}^{f}_\ell$ is the change in the default hidden state from the earlier to the later checkpoint and $\Delta\bm{h}^{x}_\ell$ is the change from the default to the recursion hidden state at the earlier checkpoint.

\begin{figure}[tbp]
\begin{subfigure}[b]{0.32\textwidth}\includegraphics[width=\textwidth]{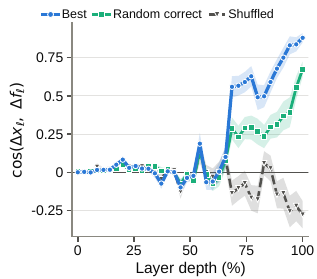}\end{subfigure}
\begin{subfigure}[b]{0.32\textwidth}\includegraphics[width=\textwidth]{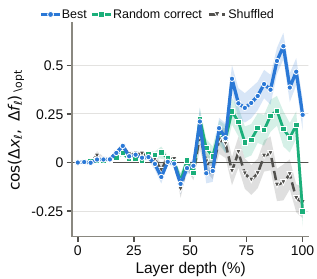}\end{subfigure}
\begin{subfigure}[b]{0.32\textwidth}\includegraphics[width=\textwidth]{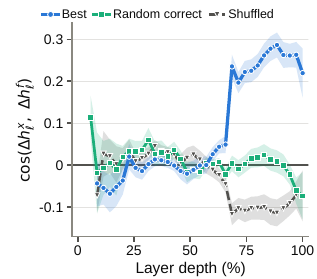}\end{subfigure}
\vspace{-0.5em}
\caption{\textbf{Post-training aligns with the best recursion route beyond shared error correction.} InternVL3.5-4B, MPO$\to$GSPO, target-set instances of MMStar. Each curve is the layer-wise cosine similarity between the post-training shift and the shift from one recursion route at the earlier checkpoint. \textbf{Left:} Logit shift. \textbf{Middle:} Logit shift with all option tokens removed. \textbf{Right:} Hidden-state shift. Both correct routes align in logit space, but only the best route keeps its alignment without option tokens and in hidden states.}
\label{fig:recursion_and_rl}
\vspace{-1em}
\end{figure}

\textbf{Logit space.} Figure~\ref{fig:recursion_and_rl} shows the InternVL3.5-4B MPO$\to$GSPO transition on MMStar. With option tokens (Left), the best and random correct routes both align strongly with post-training from about two-thirds depth, while the shuffled route falls below zero. The best route is higher, but most of this alignment is shared by any route that fixes the instance, as shared error correction predicts. Without option tokens (Middle), every curve drops and the two correct routes separate. The best route keeps a cosine of up to about 0.6, while the random correct route falls to about 0.1 to 0.2. The random correct route thus agrees with post-training mainly on the answer, whereas the best route also agrees on how the rest of the output distribution moves.

\textbf{Representation space.} Hidden states separate the routes most clearly (Figure~\ref{fig:recursion_and_rl}, Right). From about two-thirds depth, the best route aligns with post-training at 0.20 to 0.28, while the random correct route stays at or below 0.03 and the shuffled route falls to about $-0.12$. Since cosine similarity compares only directions, this gap does not come from the best route shifting the hidden state further than other correct routes do. The best route shifts it in a distinct direction, and post-training moves the default hidden state toward that same direction. Appendix~\ref{app:align} repeats all three measurements at four scales and three transitions. The separation is clearest for the RL transitions at 4B and 8B and small at 1B and 2B, where hidden-state cosines in the RL transitions stay below about 0.1.

\textbf{Summary.} Most of the logit alignment between post-training and recursion is shared error correction, because any route that fixes an instance moves its output toward the answer. On top of this, post-training aligns specifically with the best route. The best route keeps its alignment once option tokens are removed, and in hidden states it aligns with post-training where other correct routes do not. These results are consistent with post-training partly moving the default forward pass toward the computation of the best recursion route, most clearly in the RL stage of larger models.

\section{Recursion-Aware Post-Training}
\label{sec:limitation_and_recur_finetuning}
\makeatletter\@nobreakfalse\makeatother

\begin{wraptable}{r}{0.5\textwidth}
\vspace{-\intextsep}
\setlength{\tabcolsep}{4pt}
\caption{\textbf{Test-time routing helps before post-training, not after.}
Accuracy gain over the default route on ARC-Challenge along the
Qwen3-1.7B (LLM) to InternVL3.5-2B (MLLM) checkpoints, with $\rho_\mathrm{fix}$
from \S\ref{sec:dynamics}.
POLAR and Dr.LLM are means over $3$ seeds.
TFLT is training-free and deterministic.
}
\label{tab:testtime}
\centering
\small
\begin{tabular}{l|c|ccc}
\toprule
\textbf{Stage} & $\rho_\mathrm{fix}$ & \textbf{TFLT} & \textbf{Dr.LLM} & \textbf{POLAR} \\
\midrule
LLM Pretrain  & 0.321 & $+1.8$ & $+2.5$ & $+0.1$ \\
LLM Instruct  & 0.149 & $+0.6$ & $-0.5$ & $-0.4$ \\
MLLM Pretrain & 0.114 & $-0.1$ & $-0.3$ & $-0.2$ \\
MLLM GSPO     & 0.087 & $-0.3$ & $-1.2$ & $-0.6$ \\
\bottomrule
\end{tabular}
\end{wraptable}

\myparagraph{Test-time routing stops helping after post-training.}
The analysis in \S\ref{sec:dynamics} and \S\ref{sec:where} predicts that
test-time routing should help on earlier checkpoints, where $\rho_\mathrm{fix}$
is high, and find little benefit after post-training.
We test this by reproducing POLAR~\citep{li2025skiploopit},
Dr.LLM~\citep{heakl2026drllm}, and TFLT~\citep{chen2026training}
and running them along the Qwen3-1.7B to InternVL3.5-2B checkpoints.
We evaluate on ARC-Challenge, a text task that every checkpoint can answer and
whose $\rho_\mathrm{fix}$ we measure at each stage (\S\ref{sec:dynamics}).
For the two router methods, we generate MCTS-guided training paths
on the ARC-Challenge training split.
Table~\ref{tab:testtime} reports the results.
TFLT and Dr.LLM help on the pretrained LLM ($+1.8$ and $+2.5$ points) and stop helping after post-training: after LLM post-training no method gains more than $+0.6$, and on the final MLLM all three fall below the default route. POLAR gains at most $+0.1$ even on the pretrained LLM. The average gain over the three methods falls at every stage, from $+1.5$ to $-0.7$, as $\rho_\mathrm{fix}$ falls, consistent with sparse helpful routes leaving too little signal for these methods.

\begin{table}[tbp]
\caption{\textbf{Recursion-aware post-training on InternVL3.5-2B.}
\emph{Route} is the top-1 per-category route selected on the $2$k subset.
\emph{Rec.\ Baseline} applies that route at inference without training.
\emph{Rec.\ GSPO} is our recursion-aware post-training, reported as mean and
standard error over $3$ seeds.
Each cell is the average over that category's held-out benchmarks. Best accuracy per row in bold. The last row is a single model trained on all categories through the average top-1 route $\route_{14,15}$ and evaluated on all $28$ benchmarks.}
\label{tab:recurft}
\vspace{-1em}
\begin{center}
\small
\begin{tabular}{l|c|cc|cc}
\toprule
\textbf{Category} & \textbf{Route}
  & \textbf{Baseline} & \textbf{Rec.\ Baseline}
  & \textbf{GSPO} & \textbf{Rec.\ GSPO} \\
\midrule
STEM                          & (19,19) & 38.23 & 37.94 & $39.01_{\pm0.53}$ & $\textbf{40.89}_{\pm0.15}$ \\
Chart \& OCR                  & (17,18) & 55.57 & 55.13 & $56.23_{\pm0.20}$ & $\textbf{56.92}_{\pm0.24}$ \\
Spatial \& Action             & (13,15) & 47.48 & 49.64 & $49.18_{\pm0.65}$ & $\textbf{51.57}_{\pm0.62}$ \\
Knowledge \& Recognition      & (14,15) & 59.01 & 58.09 & $\textbf{59.22}_{\pm0.08}$ & $58.55_{\pm0.11}$ \\
Grounding, Counting \& Search & (2,2) & 51.19 & 50.55 & $53.40_{\pm0.27}$ & $\textbf{54.52}_{\pm0.34}$ \\
Captioning \& IF              & (2,3) & 60.09 & 59.31 & $63.58_{\pm0.37}$ & $\textbf{66.70}_{\pm0.28}$ \\
\midrule
Average     & (14,15) & 52.09 & 51.55 & $\textbf{54.07}_{\pm0.23}$ & $53.33_{\pm0.29}$ \\
\bottomrule
\end{tabular}
\end{center}
\vspace{-1em}
\end{table}

\myparagraph{Method: spending the budget at training time.}
Since the remaining budget cannot be recovered at inference, we spend it during
training.
We take the recursion route most useful for a given task type and add it to the
training forward pass.
Where standard fine-tuning only adjusts the weights behind the default forward
pass, recursion-aware fine-tuning changes the pass itself.
Block $[s,e]$ runs twice, and because both passes share weights, the optimizer
can lower the loss only by making those layers produce representations that
stay useful after re-entry.
This is a stronger constraint than standard fine-tuning.
Fixing the route in advance makes explicit what \S\ref{sec:where} suggests post-training does only partly and implicitly, and installs re-entry-stable representations in the repeated block, an inductive bias distinct from the standard RL stages, which mainly sharpen outputs the model can already reach.
Trainable parameters match standard fine-tuning, and each step costs $1.06$ to
$1.23\times$ the wall-clock time depending on block size.

\myparagraph{Route selection.}
We enumerate all routes on a $2$k-instance subset of Vero-600k and select the
top-1 route per task category by accuracy.
No test instance takes part.
We use the six Vero categories: STEM, Chart \& OCR, Spatial \& Action,
Knowledge \& Recognition, Grounding, Counting \& Search, and Captioning \& IF.
The selected routes follow the functional hierarchy from prior layer-role
analyses~\citep{shi2026vision,yu2025multimodal}, where perception favors
early-layer routes and reasoning favors mid-to-late routes.

\myparagraph{Setup.}
We fine-tune InternVL3.5-2B ($L{=}28$) on each of the six Vero-600k category
splits independently ($100$k instances each) using that category's top-1 route.
Each resulting model is evaluated on a separate benchmark suite that does not
overlap with the route-selection subset, listed in
Appendix~\ref{app:eval-benchmarks}.
We compare standard GSPO~\citep{zheng2025gspo} trained with default route $\route_0$ against recursion-aware GSPO trained with per-category top-1 route under identical data, schedule, and trainable parameters, with a grid search
over learning rates $\{$1e-5, 1e-6$\}$.
SFT is not a baseline, because the model has already been through SFT and RL,
and \citet{sarch2026vero} report that further SFT does not help on their data.
Following the short-answer setting of \citet{sarch2026vero}, we suppress chain-of-thought generation in both regimes, so that any difference comes from the recursion route rather than longer generation, and the reward is the task-level outcome from the Vero scorer alone (details in Appendix~\ref{app:imple_details}).

\myparagraph{Results.}
Table~\ref{tab:recurft} reports per-category accuracy, alongside the accuracy
of applying the selected route at inference without training (Rec.\ Baseline),
which isolates the training effect from inference-time depth.
Recursion-aware GSPO outperforms standard GSPO on five of the six categories,
with the largest gains on Captioning \& IF ($+3.1$ points) and Spatial \&
Action ($+2.4$ points).
Rec.\ Baseline stays at or below the baseline in five of the six categories and
never reaches Rec.\ GSPO. In other words, applying the same route at inference without training rarely improves accuracy, so the gain comes from the re-entry constraint, not the added depth. Rec.\ GSPO falls behind only on Knowledge \& Recognition, matching \citet{zhu2025scaling},
who find looped models add no knowledge capacity, though for models looped from
scratch.
The overall pattern is consistent: knowledge-heavy categories stay flat or
degrade slightly (Knowledge \& Recognition and Chart \& OCR), while perception
(Captioning \& IF and Grounding, Counting \& Search) and reasoning
(Spatial \& Action and STEM) improve.
These gains require one model per category.
A single model trained on all categories through the average top-1 route $\route_{14,15}$ falls behind standard GSPO ($53.33$ vs.\ $54.07$, last row of Table~\ref{tab:recurft}), since this route helps mid-layer tasks but hurts categories whose optimal routes lie at other depths (Figure~\ref{fig:vero_heatmap}).
Appendix~\ref{app:full-results} gives per-benchmark numbers,
Appendix~\ref{app:generalize_rec_post_training} applies the same protocol to
three more backbones, and Appendix~\ref{app:recurft-ablations} reports ablations
controlling for compute, route selection, and category match.

\begin{figure}[t]
\centering
\includegraphics[width=\textwidth]{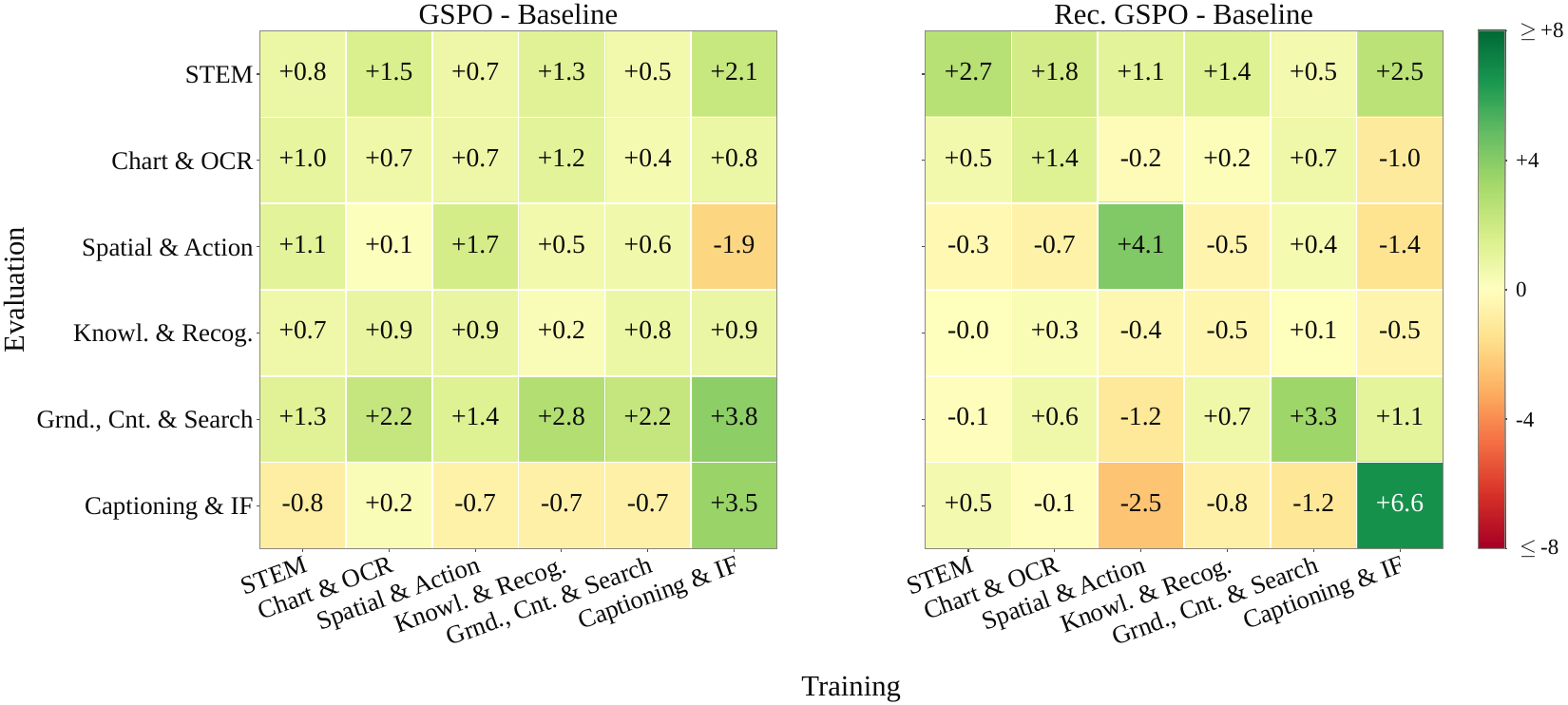}
\caption{\textbf{Cross-category transfer of the per-category checkpoints} (InternVL3.5-2B).
Each column is a checkpoint trained on one Vero category, and each row is a held-out evaluation category.
Each cell is the category accuracy minus that of the untrained baseline and the diagonal is the in-category result of Table~\ref{tab:recurft}.
\textbf{Left:} Standard GSPO.
\textbf{Right:} Recursion-aware GSPO, with each checkpoint evaluated through its own training route.}
\label{fig:cross_category}
\end{figure}

\myparagraph{Cross-category transfer.}
Figure~\ref{fig:cross_category} evaluates each of the six per-category checkpoints of Table~\ref{tab:recurft} on all six category suites and reports the change relative to the untrained baseline.
Each Rec.\ GSPO checkpoint keeps its training route at evaluation, since the route is part of the trained model.
The two methods trade in-category gains against transfer.
Standard GSPO transfers broadly: $25$ of its $30$ off-diagonal cells are positive, with a mean of $+0.8$ points, about half its mean in-category gain of $+1.5$.
Rec.\ GSPO instead concentrates its gains on the training category: its in-category gain averages $+2.9$ points, and for five of the six evaluation categories the matching checkpoint is the best of the six.
Off the diagonal it transfers little: the cells average close to zero and $14$ of the $30$ are negative, with the largest losses on Captioning \& IF and Spatial \& Action, while STEM improves under every Rec.\ GSPO checkpoint ($+0.5$ to $+2.7$ points).
Recursion-aware post-training therefore specializes the model to the category whose route it is trained through, consistent with the weaker single average-route model in Table~\ref{tab:recurft}.

\section{Related Work}
\label{sec:related}

\myparagraph{Layer reuse in frozen models.}
POLAR~\citep{li2025skiploopit} and Dr.LLM~\citep{heakl2026drllm} search
per-instance chains of skipped and repeated layers on frozen text LLMs and
train routers over that space.
Inner Loop Inference~\citep{lys2026innerloop} and Training-Free Looped
Transformers~\citep{chen2026training} re-apply a contiguous mid-stack block at
inference.
Our contribution is the measurement regime.
We enumerate a small, closed route family exhaustively, which yields a budget
that is comparable across checkpoints.

\myparagraph{Training with reused depth.}
Think-at-Hard~\citep{fu2025think} iterates latent depth at hard tokens with a
depth-aware LoRA\@.
RecursiveVLM~\citep{xu2026recursivevlm} builds recursion into multimodal
training from initialization.
Universal Transformers~\citep{dehghani2019universal}, looped
models~\citep{zhu2025scaling,saunshi2025reasoning,geiping2026scaling,mcleish2025teaching},
and Relaxed Recursive Transformers~\citep{bae2024relaxed} tie weights by
construction and train from scratch.
Our contribution is which route to use and why, chosen from the model's own
exhaustively measured per-category utility map and applied to an already
post-trained model.

\myparagraph{What post-training does to model capabilities.}
\citet{chen2026does} show that RL sharpens sampling toward solutions the model
can already produce, and \citet{matsutani2026rl} show that RL compresses
incorrect trajectories while SFT expands correct ones.
Our analysis gives independent support from a different measurement space.
In contrast, prolonged RL~\citep{liu2025prorl} and RL on tasks designed to
require new capabilities~\citep{shen2026does} can solve problems that the base
model fails at any sampling budget, settings our measurements do not cover.
\citet{zhang2026one} show that a single middle layer recovers most of RL's
gain, and \citet{mukherjee2026reinforcement} show that RL updates a sparse
subnetwork.
Appendix~\ref{app:weightspace} compares RL's per-layer weight updates with the layers that best routes repeat.
Layer-role analyses~\citep{shi2026vision,yu2025multimodal} place perception
early and OCR deepest, and our per-category route ordering recovers this
independently.

\section{Discussion, Limitations, and Conclusion}
\label{sec:discussion}

\myparagraph{Modality asymmetry.}
We also apply the route enumeration to vision-encoder (ViT) blocks instead of
LLM decoder layers.
Recursion helps in both places but less reliably in the vision encoder, and the gap is about location rather than count: on Qwen2.5-VL-7B the ViT family is larger than the LLM decoder family ($529$ versus
$407$ routes), yet its instance-level headroom is $16$ points smaller.
Recursion capacity in a multimodal model is therefore better spent on the
decoder (Appendix~\ref{app:modality_asymmetry}).

\myparagraph{Task-wise depth structure.}
The layers the best route covers per task type match known layer-role structure
in MLLMs~\citep{shi2026vision,yu2025multimodal}: perception errors are fixed
early, reasoning errors mid-stack, and OCR errors late.
This makes the per-category route selection in
\S\ref{sec:limitation_and_recur_finetuning} principled rather than arbitrary,
and explains why no single route helps in aggregate while per-category routes do (Appendix~\ref{app:task_wise}).

\myparagraph{Can post-training fully replace recursion?}
Our results show that standard post-training pipelines consume part of the recursion
budget in a pretrained backbone and partly absorb its recursive structure into the default
forward pass.
Recursive architectures may nonetheless keep
structural advantages that post-training alone cannot recover.
First, recursion-aware post-training beats standard fine-tuning even on a fully
post-trained model, which would not happen had post-training fully replaced recursion.
Second, models trained to be recursive from
initialization~\citep{dehghani2019universal,zhu2025scaling,geiping2026scaling}
show different convergence and generalization on depth-sensitive tasks than
models adapted for recursion after post-training.
Third, our analysis covers only a single re-execution of a fixed route, whereas a model designed for variable-depth recursion could adapt depth to instance difficulty instead of fixing it at training time.
We therefore claim only that standard post-training partly internalizes recursive structure and that recursion-aware post-training can use the budget that remains.
Whether a from-scratch recursive architecture avoids spending its own budget
during SFT and RL is left for future work.

\myparagraph{Limitations.}
Our recursion family repeats one contiguous block once.
Wider families that allow multiple repetitions or layer skipping exist, but
Appendix~\ref{app:oracle-controls} shows that ours reaches comparable oracle
coverage at matched cardinality, so the budget we measure is representative.
Our cross-stage analysis relies on InternVL3 and InternVL3.5 because these are,
to our knowledge, the only MLLM families that release intermediate checkpoints
after both SFT and RL.
Our RL findings therefore cover the standard MPO and GSPO stages of these
releases on general benchmarks.
Recursion-aware post-training trains one model per category, needs the category at inference, and leaves unseen categories to future work.
Finally, we do not study thinking models that generate chain-of-thought tokens, and how latent depth recursion interacts with such reasoning is a natural next step.

\myparagraph{Conclusion.}
Across released LLMs and MLLMs, post-training shrinks the recursion budget and makes the rest harder to reach, so test-time routing that helps a pretrained LLM gives little or no gain afterwards.
On newly learned instances, post-training's hidden-state updates align more with the best recursion route than with null routes, suggesting it partly internalizes the recursive structure.
Recursion-aware post-training spends the remaining budget deliberately through a fixed per-category route, outperforming standard GSPO in most categories at the cost of one model per category.

\section*{Acknowledgements.} 
This work was partially funded by the ERC (853489- DEXIM) and the Alfried Krupp von Bohlen und Halbach Foundation, which we thank for their generous support. This work benefited from Hi! PARIS and State funding managed by the French National Research Agency (ANR) under the France 2030 program, reference ANR-23-IACL-0005. The authors gratefully acknowledge the Gauss Centrefor Supercomputinge.V.(www.gauss-centre.eu) for funding this project by providing computing time on the Supercomputer JUPITER at Jülich Supercomputing Centre (JSC) and the use of the HPC cluster at Helmholtz Munich for the computational resources used in this study.

\subsection*{Reproducibility statement}
All checkpoints used in this paper are publicly available on HuggingFace under their respective licenses, as listed in Appendix~\ref{app:models}.
The recursion enumeration requires no training and is fully deterministic given the decoding procedure described in Appendix~\ref{app:scoring}.
Recursion-aware post-training uses the same data, schedule, and codebase as the standard fine-tuning baselines, with the only modification being the addition of the fixed recursion route to the training forward pass.

\subsection*{Ethics statement}
This work analyses and fine-tunes publicly released models on publicly released benchmarks.
Recursion fine-tuning inherits the biases of the underlying checkpoints and of Vero-600k.
It neither adds nor removes safety training, and we did not evaluate its effect on refusal behaviour, which is a gap for any deployment.

\subsection*{AI use statement}
Large language models were used for grammar checking and sentence-level rephrasing during paper writing. They were also used to implement the analysis and training code, under the authors' responsibility. All scientific claims and conclusions are the authors' own.

\bibliography{iclr2027_conference}
\bibliographystyle{iclr2027_conference}

\newpage
\appendix
\section*{Appendix Overview}

This appendix provides supplementary details, extended results, and ablations for the main paper.

\vspace{0.5em}
\textbf{\ref{app:analysis_setup}. Analysis Setup}\\[2pt]
\indent\quad\textbf{\ref{app:scoring}. Decoding and Scoring:} Gibberish detection, answer extraction rules, and LLM-as-judge.\\
\indent\quad\textbf{\ref{app:models}. Models and Benchmarks:} Full checkpoint list and benchmark descriptions.

\vspace{0.5em}
\textbf{\ref{app:oracle_budget}. Extended Oracle and Budget Analysis}\\[2pt]
\indent\quad\textbf{\ref{app:videoif}. Oracle on Video and Free-Form Generation:} Two-oracle gap beyond MMStar.\\
\indent\quad\textbf{\ref{app:oracle-controls}. Matched-Cardinality Oracle Controls:} Comparison with MCTS route families and temperature sampling.

\vspace{0.5em}
\textbf{\ref{app:post_training_dynamics}. Post-Training Dynamics}\\[2pt]
\indent\quad\textbf{\ref{app:transitions}. Bucket Transition Matrices:} Full instance-category flows on MMStar and ARC-Challenge.\\
\indent\quad\textbf{\ref{app:cka}. Inter-Layer Similarity:} CKA analysis across scale and training stages.

\vspace{0.5em}
\textbf{\ref{app:alignment_analysis}. Alignment Analysis}\\[2pt]
\indent\quad\textbf{\ref{app:weightspace}. Weight-Space Comparison:} Per-layer weight-update norms vs.\ best-route layer frequency for all transitions.\\
\indent\quad\textbf{\ref{app:align}. Logit and Representation Alignment:} Full transition set for logit and hidden-state alignment.

\vspace{0.5em}
\textbf{\ref{app:additional_analysis}. Additional Analysis}\\[2pt]
\indent\quad\textbf{\ref{app:modality_asymmetry}. Modality Asymmetry:} LLM decoder vs.\ ViT encoder recursion.\\
\indent\quad\textbf{\ref{app:task_wise}. Task-Wise Depth Structure:} Per-category optimal route distributions.

\vspace{0.5em}
\textbf{\ref{app:recursion_aware}. Recursion-Aware Post-Training}\\[2pt]
\indent\quad\textbf{\ref{app:imple_details}. Implementation Details:} Vero categories, reward, GSPO objective.\\
\indent\quad\textbf{\ref{app:hyperparameter}. Training Hyperparameters:} GSPO configuration for recursion-aware post-training.\\
\indent\quad\textbf{\ref{app:eval-benchmarks}. Held-Out Evaluation Benchmarks:} Per-category benchmark suites. \\
\indent\quad\textbf{\ref{app:vero_heatmap}. Route Utility Heatmap:} Per-category route selection on Vero subset.\\
\indent\quad\textbf{\ref{app:generalize_rec_post_training}. Generalization to Other Models:} Results on additional backbones.\\
\indent\quad\textbf{\ref{app:full-results}. Extra Results:} Per-category and average-route evaluation.\\
\indent\quad\textbf{\ref{app:recurft-ablations}. Ablations:} Compute and hyperparameter, route-selection, and cross-category route controls.

\newpage

\section{Analysis Setup}
\label{app:analysis_setup}

\subsection{Decoding and Scoring}
\label{app:scoring}

During analysis, every route on every instance is decoded greedily with a fixed token budget of $32$, extended to $512$ for MIA-Bench~\citep{qian2024miabench}.
The same setting is used for every route on a given benchmark, so differences between routes come solely from the route itself.

Our scoring pipeline has two stages: a gibberish detector and a rule-based answer extractor.
Because models have not been trained with recursion routes, non-default routes occasionally produce degenerate outputs.
The gibberish detector filters these before scoring to prevent broken strings from accidentally matching a correct answer.
Table~\ref{tab:gibberish} lists the failure patterns it catches.

For lettered ground truths, we look for explicit cues such as ``the answer is B'' or a bracketed letter rather than the first bare capital letter, which is easily confused with an article or unrelated token.
We also read the question's own option list so that a route merely listing several options is not credited with choosing one, and so that a lettered prediction can be matched against a worded ground truth.
Table~\ref{tab:hedged} shows examples of indirect answers that our extractor resolves correctly despite not being plain string matches.

For long-form responses (MIA-Bench), we use Qwen3-32B~\citep{yang2025qwen3} as an LLM judge, which scores each component and returns a total out of $10$.
To keep this consistent with the binary $\mathrm{acc}(\vx,\route)$ used elsewhere, we count a route as correct only when it earns a perfect score.

\begin{table}[h]
\caption{\textbf{Patterns caught by the gibberish detector.}}
\label{tab:gibberish}
\begin{center}
\small
\renewcommand{\arraystretch}{1.3}
\begin{tabular}{cp{3.6cm}p{7cm}}
\toprule
\textbf{\#} & \textbf{Pattern} & \textbf{Example} \\
\midrule
1 & Empty output & \texttt{(blank)} \\
2 & Character-level repetition & \texttt{00000000000000000000} \\
3 & Word-level repetition & \texttt{-nessesque-nessesque-nessesque} \\
4 & Phrase-level repetition & \texttt{The answer is 18. The answer is 18. The answer is 18.} \\
5 & Language switching & Mixed use of English and CJK \\
6 & Markup format & \texttt{\{"content": "80"\}\{"content": "80"\}} \\
7 & Punctuation repetition  & \texttt{e: e: e: e(e; e:} \\
8 & Camel Case & \texttt{TheAnswerIsDefinitelyOptionB} \\
\bottomrule
\end{tabular}
\end{center}
\end{table}

\begin{table}[h]
\caption{\textbf{Indirect answers correctly matched to ground truth.} These outputs pass the gibberish gate and are resolved to the correct answer.}
\label{tab:hedged}
\begin{center}
\small
\renewcommand{\arraystretch}{1.3}
\begin{tabular}{cp{9.5cm}p{1.4cm}}
\toprule
\textbf{\#} & \textbf{Model output} & \textbf{GT} \\
\midrule
1 & \texttt{The answer is A.} & A \\
2 & \texttt{I think the answer is A, since the chart clearly trends upward toward the end.} & A \\
3 & \texttt{(C) is correct.} & C \\
4 & \texttt{Based on the image, option D seems to best match the description.} & D \\
5 & \texttt{The answer is (B) Blue.} & Blue \\
\bottomrule
\end{tabular}
\end{center}
\end{table}

\subsection{Models and Benchmarks}
\label{app:models}

Table~\ref{tab:checkpoints} lists all checkpoints used in this paper, all publicly available on HuggingFace.
For InternVL3 and InternVL3.5, we include every released intermediate post-training stage in addition to the final checkpoint.
Table~\ref{tab:benchmarks} lists the benchmarks used in our analysis.

\begin{table}[h]
\caption{\textbf{Model checkpoints.}}
\label{tab:checkpoints}
\begin{center}
\small
\renewcommand{\arraystretch}{1.3}
\setlength{\tabcolsep}{3pt}
\begin{tabular}{clp{9.0cm}}
\toprule
\textbf{\#} & \textbf{Family} & \textbf{Checkpoint} \\
\midrule
1 & Qwen3 & \texttt{Qwen3-\{0.6B,1.7B,4B,8B\}} \newline
\texttt{Qwen3-\{0.6B,1.7B,4B,8B\}-Base}\\
2 & LLaVA-OneVision & \texttt{llava-onevision-qwen2-\{0.5b,7b\}-ov} \\
3 & LLaVA-OneVision-1.5 & \texttt{LLaVA-OneVision-1.5-\{4B,8B\}-Instruct} \\
4 & Qwen2.5-VL & \texttt{Qwen2.5-VL-\{3B,7B\}-Instruct} \\
5 & Qwen3-VL & \texttt{Qwen3-VL-\{2B,4B,8B\}-Instruct} \\
6 & Phi-4-Multimodal & \texttt{Phi-4-multimodal-instruct} \\
7 & Gemma 3 & \texttt{gemma-3-\{4b,12b,27b\}-it} \\
8 & InternVL3 & \texttt{InternVL3-\{1B,2B,8B,14B\}} \newline \texttt{InternVL3-\{1B,2B,8B,14B\}-\{Pretrained,Instruct\}} \\
9 & InternVL3.5 & \texttt{InternVL3\_5-\{1B,2B,4B,8B\}} \newline \texttt{InternVL3\_5-\{1B,2B,4B,8B\}-\{Pretrained,Instruct,MPO\}} \\
\bottomrule
\end{tabular}
\end{center}
\end{table}

\begin{table}[h]
\caption{\textbf{Analysis benchmarks.}}
\label{tab:benchmarks}
\begin{center}
\small
\renewcommand{\arraystretch}{1.3}
\begin{tabular}{lp{1.2cm}p{3.7cm}}
\toprule
\textbf{Benchmark} & \textbf{Size} & \textbf{Answer format} \\
\midrule
ARC-Challenge~\citep{clark2018think} & $1{,}172$ & Multiple choice \\
MMStar~\citep{chen2024mmstar} & $1{,}500$ & Multiple choice \\
ChartQA-lite~\citep{masry2022chartqa} & $500$ & Short free-form \\
Video-MME-sub~\citep{fu2025videomme} & $600$ & Multiple choice \\
EgoSchema-sub~\citep{mangalam2023egoschema} & $500$ & Multiple choice \\
MIA-Bench~\citep{qian2024miabench} & $400$ & Free-form, LLM judge \\
\bottomrule
\end{tabular}
\end{center}
\end{table}

\section{Extended Oracle and Budget Analysis}
\label{app:oracle_budget}

\subsection{Oracle Generalizes to Video and Free-Form Generation}
\label{app:videoif}

Table~\ref{tab:videoif} extends both oracles to video (Video-MME-sub, EgoSchema-sub), short free-form answers (ChartQA-lite), and long-form generation (MIA-Bench) for the two models used throughout the paper.
The pattern of \S\ref{sec:budget} holds in every cell: the instance oracle gains $+12.6$ to $+37.8$ points while the best single fixed non-default route gains at most $+5.2$.
Long-form generation scored by the judge behaves identically, with $+26.6$ and $+31.5$ instance-level gains against $+1.3$ and $+2.8$ task-level gains.
The budget is therefore not specific to multiple-choice perception.

The two columns should be read together.
On Qwen2.5-VL-7B/ChartQA-lite, the best fixed route $(26,26)$ ties the baseline exactly ($+0.00$) while the instance oracle sits $+12.6$ above it: useful routes are entirely instance-specific.
Note that $\route_0$ is excluded from the task-level search by construction, so that column may fall below baseline.
The winning routes share no common location across models, consistent with the non-transfer observed in Figure~\ref{fig:universal_but_inaccessible}.

\begin{table}[h]
\caption{\textbf{Task-level vs.\ instance-level oracle beyond MMStar.}
$\mathrm{Oracle}_{\mathrm{task}}$ is the best single non-default route applied uniformly ($\route_0$ excluded, winning route shown).
$\mathrm{Oracle}_{\mathrm{inst}}$ is the per-instance best over all routes.
$\Delta$ is relative to that row's baseline.
MIA-Bench reports mean Qwen3-32B judge score.}
\label{tab:videoif}
\begin{center}
\small
\setlength{\tabcolsep}{5pt}
\begin{tabular}{llccccccc}
\toprule
& & & & \multicolumn{3}{c}{\textbf{$\mathrm{Oracle}_{\mathrm{task}}$}} & \multicolumn{2}{c}{\textbf{$\mathrm{Oracle}_{\mathrm{inst}}$}} \\
\cmidrule(lr){5-7}\cmidrule(l){8-9}
\textbf{Model} & \textbf{Task} & $n$ & base & score & $\Delta$ & route & score & $\Delta$ \\
\midrule
InternVL3.5-8B & MMStar          & 1500 & 66.87 & 67.80 & $+0.93$ & $(16,23)$ & 97.87 & $+31.00$ \\
($L = 36$,     & ChartQA-lite    &  500 & 79.20 & 81.00 & $+1.80$ & $(13,17)$ & 95.00 & $+15.80$ \\
$|\Rrec| = 667$) & MIA-Bench     &  400 & 62.69 & 63.95 & $+1.26$ & $(28,28)$ & 89.25 & $+26.56$ \\
               & Video-MME-sub   &  600 & 67.50 & 69.00 & $+1.50$ & $(15,16)$ & 97.00 & $+29.50$ \\
               & EgoSchema-sub   &  500 & 64.40 & 69.60 & $+5.20$ & $(3,3)$   & 94.00 & $+29.60$ \\
\midrule
Qwen2.5-VL-7B  & MMStar          & 1500 & 61.87 & 62.87 & $+1.00$ & $(19,19)$ & 98.33 & $+36.47$ \\
($L = 28$,     & ChartQA-lite    &  500 & 83.00 & 83.00 & $+0.00$ & $(26,26)$ & 95.60 & $+12.60$ \\
$|\Rrec| = 407$) & MIA-Bench     &  400 & 57.34 & 60.11 & $+2.77$ & $(18,21)$ & 88.89 & $+31.54$ \\
               & Video-MME-sub   &  600 & 63.67 & 64.83 & $+1.17$ & $(12,15)$ & 98.00 & $+34.33$ \\
               & EgoSchema-sub   &  500 & 59.60 & 64.00 & $+4.40$ & $(0,0)$   & 97.40 & $+37.80$ \\
\bottomrule
\end{tabular}
\end{center}
\end{table}

\subsection{Matched-Cardinality Oracle Controls and Route Family Comparison}
\label{app:oracle-controls}

An instance oracle over $|\Rrec|$ actions is a maximum over $|\Rrec|$ chances.
Before interpreting its magnitude we must ask what any other action set of the same size would deliver.
We run two comparisons: (1)~$N = |\Rrec|$ i.i.d.\ draws at temperature $1.0$ (top-$p = 1.0$, top-$k$ disabled, no repetition penalty), which is best-of-$N$ sampling at exactly the recursion budget, and (2)~a Monte Carlo route family of the same cardinality, where each route is a randomly sampled chain of layer-level skip and repeat operations from the space used by POLAR and Dr.LLM, truncated to $N$ unique routes.
Prompts, image tiling, decode length, and scorer are shared with the route sweep.
Table~\ref{tab:oraclecontrol} reports results for our family and temperature sampling.
Table~\ref{tab:familycomparison} compares all three families.

\myparagraph{The oracle magnitude reflects model headroom, not the specific route family.}
At matched cardinality, all action sets land on similar oracles.
Over the six (model $\times$ task) cells, gains differ by at most $2.0$ points between our family and temperature sampling, and by at most $2.0$ points between our family and the Monte Carlo route family.
The sign of the difference is inconsistent. Thus, a large instance oracle can be the generic behavior of ${\sim}10^2$ actions on these benchmarks, reflecting headroom above greedy decoding rather than the only property of latent depth.

In other words, both the recursion oracle and the best-of-$N$ oracle may reflect the same underlying budget: instances the model can answer correctly by some process but does not by default.
Post-training shrinks this budget.
RL has been reported to sharpen the default path toward correct outputs the model could already sample~\citep{chen2026does}, and in the RL stages we measure no out-of-reach instance becomes correct (\S\ref{sec:dynamics}).

\myparagraph{Routes produce more answer variation than sampling.}
A route changes the answer on $37.4$--$42.3\%$ of instances, compared to $13.4$--$25.4\%$ for temperature sampling: recursion moves the answer $2$--$3\times$ as often.
Normalizing the oracle gain by this rate, sampling returns $1.7$--$3.0\times$ more oracle per unit of answer change.
On MIA-Bench both sets change essentially every answer ($98.1$--$98.8\%$) and the normalized numbers coincide.
Re-executing a route is thus a high-variance intervention, and what recursion offers is not a well-behaved neighborhood of the default answer.

\myparagraph{Comparable coverage to larger search families.}
A natural concern is that our small route family understates the true budget.
Table~\ref{tab:familycomparison} addresses this directly: we search the larger MCTS space until it yields $N = |\Rrec|$ distinct layer programs per instance.
All three families land within $3.5$ points of one another, and ours is within $2.0$ points of the searched one.
At $k = N$ every family sits at $96$--$100\%$, near saturation.
Since the MCTS search is reward-guided, its oracle overestimates what a random draw of $N$ programs would give, making this a conservative comparison for our family.
We therefore use the oracle gap as an upper bound on what any selector of similar budget can achieve.

\begin{table}[h]
\caption{\textbf{Matched-cardinality control: recursion routes vs.\ temperature sampling at $N = |\Rrec|$.}
Both action sets hold exactly $N$ members.
The $k$ columns are the expected maximum over a random $k$-subset, so $k{=}N$ is the instance oracle.
$\Delta$ is oracle minus that row's base, and ``chg'' is the fraction of actions that change the answer.
MIA-Bench entries are mean Qwen3-32B judge score.}
\label{tab:oraclecontrol}
\begin{center}
\small
\setlength{\tabcolsep}{4pt}
\begin{tabular}{llcrrrrrrr}
\toprule
& & & & \multicolumn{4}{c}{\textbf{$\mathrm{Oracle}_{\mathrm{inst}}$}} & & \\
\cmidrule(lr){5-8}
\textbf{Model / task} & \textbf{action set} & $N$ & base & $k{=}8$ & $k{=}32$ & $k{=}128$ & $k{=}N$ & $\Delta$ & chg \\
\midrule
\multicolumn{10}{l}{\emph{InternVL3.5-8B ($L = 36$)}} \\
\;\;MMStar        & routes   & 667 & 66.87 & 75.90 & 83.59 & 91.13 & \textbf{97.87} & $+31.00$ & 39.1\% \\
                  & sampling & 667 & 66.87 & 81.25 & 88.04 & 92.97 & 96.33 & $+29.47$ & 13.4\% \\
\;\;ChartQA-lite  & routes   & 667 & 79.20 & 85.86 & 90.17 & 92.81 & 95.00 & $+15.80$ & 42.3\% \\
                  & sampling & 667 & 79.20 & 87.71 & 91.62 & 94.07 & \textbf{95.80} & $+16.60$ & 14.8\% \\
\;\;MIA-Bench     & routes   & 667 & 62.69 & 74.93 & 82.19 & 86.44 & 89.25 & $+26.56$ & 98.3\% \\
                  & sampling & 667 & 62.55 & 78.38 & 84.49 & 88.19 & \textbf{90.68} & $+28.12$ & 98.5\% \\
\midrule
\multicolumn{10}{l}{\emph{Qwen2.5-VL-7B ($L = 28$)}} \\
\;\;MMStar        & routes   & 407 & 61.87 & 76.60 & 88.12 & 95.72 & 98.33 & $+36.47$ & 42.1\% \\
                  & sampling & 407 & 61.87 & 85.15 & 94.05 & 97.79 & \textbf{98.93} & $+37.07$ & 25.4\% \\
\;\;ChartQA-lite  & routes   & 407 & 83.00 & 88.10 & 91.50 & 93.77 & 95.60 & $+12.60$ & 37.4\% \\
                  & sampling & 407 & 83.00 & 90.36 & 93.72 & 96.09 & \textbf{97.60} & $+14.60$ & 18.7\% \\
\;\;MIA-Bench     & routes   & 407 & 57.34 & 72.32 & 80.73 & 86.11 & \textbf{88.89} & $+31.54$ & 98.1\% \\
                  & sampling & 407 & 57.34 & 73.54 & 81.12 & 85.96 & 88.55 & $+31.21$ & 98.8\% \\
\bottomrule
\end{tabular}
\end{center}
\end{table}

\begin{table}[h]
\caption{\textbf{Oracle comparison across route families at matched cardinality $N = |\Rrec|$.}
All three families hold exactly $N$ actions.
``MCTS family'' denotes $N$ routes sampled from the layer-skip-and-repeat space used by POLAR and Dr.LLM with no ground-truth guidance.
$\Delta$ is oracle minus baseline.
Results on MMStar.}
\label{tab:familycomparison}
\begin{center}
\small
\begin{tabular}{llccc}
\toprule
\textbf{Model} & \textbf{Action family} & $N$ & \textbf{$\mathrm{Oracle}_{\mathrm{inst}}$} & $\Delta$ \\
\midrule
InternVL3.5-8B & Our recursion family & 667 & 97.87 & $+31.00$ \\
               & MCTS route family    & 667 & 99.87 & $+33.00$ \\
               & Temperature sampling & 667 & 96.33 & $+29.47$ \\
\midrule
Qwen2.5-VL-7B  & Our recursion family & 407 & 98.33 & $+36.47$ \\
               & MCTS route family    & 407 & 98.87 & $+37.00$ \\
               & Temperature sampling & 407 & 98.93 & $+37.07$ \\
\bottomrule
\end{tabular}
\end{center}
\end{table}

\section{Post-Training Dynamics}
\label{app:post_training_dynamics}

\subsection{Bucket Transition Matrices}
\label{app:transitions}

\begin{figure}[h]
\centering
\includegraphics[width=\appwide]{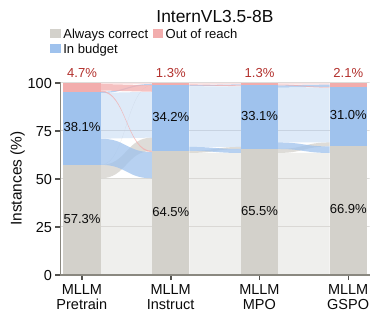}%
\includegraphics[width=\appnarrow]{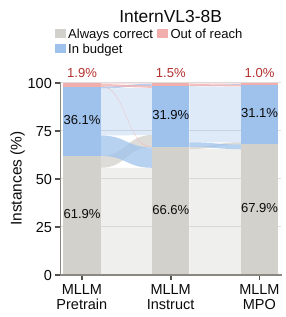}%
\includegraphics[width=\appwide]{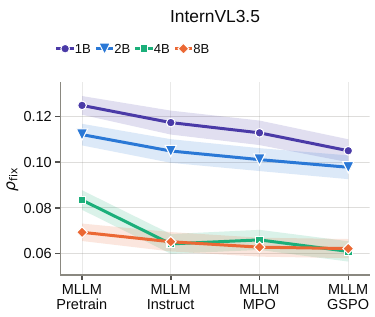}%
\includegraphics[width=\appnarrow]{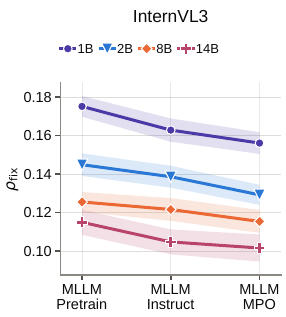}%
\caption{\textbf{Post-training spends the recursion budget on MMStar.}
All results pooled over InternVL3.5 (Pretrained, Instruct, MPO, GSPO) and InternVL3 (Pretrained, Instruct, MPO).
\textbf{Left pair:} Bucket population flow at 8B scale.
The recursion budget (blue) decreases with each training stage.
\textbf{Right pair:} $\rho_\mathrm{fix}$ across training stages, one line per scale.
Recursion fix density decreases consistently, weakening the signal available to test-time routers.}
\label{fig:post_training_mmstar}
\end{figure}

Figure~\ref{fig:post_training_mmstar} extends the budget analysis of \S\ref{sec:dynamics} to MMStar, showing bucket population flows and $\rho_\mathrm{fix}$ across training stages for InternVL3.5 and InternVL3 at the 8B scale.
The recursion budget (in-budget fraction) decreases with each post-training stage, and $\rho_\mathrm{fix}$ falls consistently, weakening the training signal available to any test-time router.

\begin{figure}[h]
\centering
\setlength{\tabcolsep}{1pt}
\begin{tabular}{@{}cc@{}}
  \includegraphics[width=0.597\textwidth]{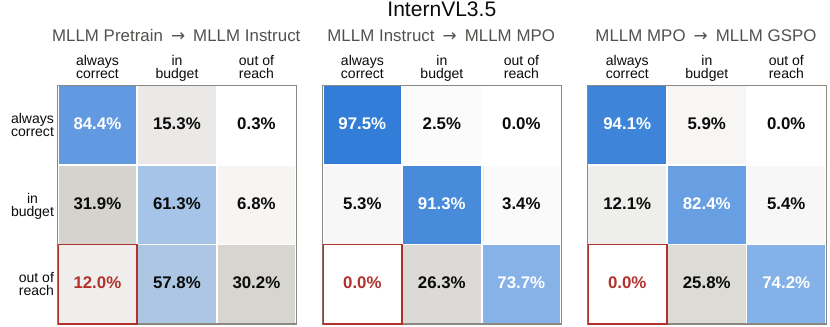} &
  \includegraphics[width=0.398\textwidth]{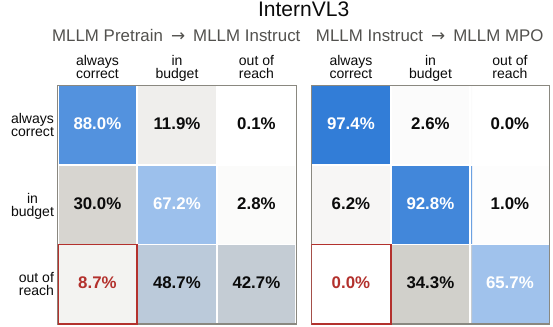} \\
\end{tabular}
\caption{\textbf{Instance-bucket transitions on MMStar.}
\textbf{Left}: InternVL3.5, pooled over 1B, 2B, 4B, 8B scales.
\textbf{Right}: InternVL3, pooled over 1B, 2B, 8B, 14B scales.
Rows are the bucket at the earlier checkpoint, columns at the later one.
The boxed cell is the out-of-reach$\,\to\,$always-correct flow, which is an exact zero at every RL step and nonzero only under SFT.}
\label{fig:transitions_mmstar}
\end{figure}

\begin{figure}[h]
\centering
\includegraphics[width=\textwidth]{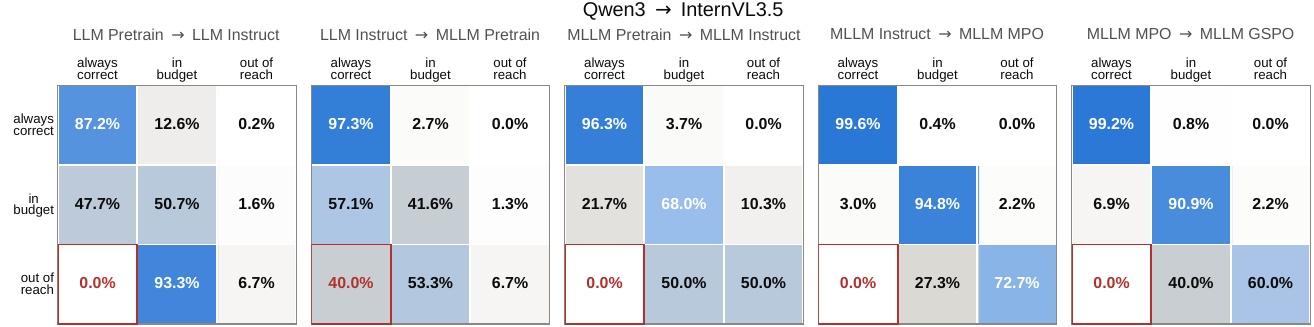}
\caption{\textbf{Instance-bucket transitions on ARC-Challenge along the text-LLM$\,\to\,$MLLM checkpoints.}
Qwen3-\{0.6B,1.7B,4B,8B\}$\,\to\,$InternVL3.5-\{1B,2B,4B,8B\}.
Every checkpoint shares the Qwen3 decoder, so the route family is identical along the checkpoints and all five panels are directly comparable.
The boxed cell is the out-of-reach$\,\to\,$always-correct flow.}
\label{fig:transitions_arc}
\end{figure}

Figures~\ref{fig:transitions_mmstar} and~\ref{fig:transitions_arc} report the complete per-cell transition matrices.
Each matrix shows how instances move between the three categories (always-correct, in-budget, out-of-reach) across consecutive checkpoints.
Rows are the bucket at the earlier checkpoint, columns at the later one, and each row sums to $100\%$.

The key observation is the boxed cell: the out-of-reach$\,\to\,$always-correct flow.
Under every RL transition (Instruct$\to$MPO, MPO$\to$GSPO), this count is an exact zero at every scale in both families.
In these transitions, RL never produces a correct default-path answer for an instance that no recursion route could solve at the prior checkpoint.
Under SFT, the same entry is nonzero: $12.0\%$ for InternVL3.5 and $8.7\%$ for InternVL3.
This dissociation indicates that, in these pipelines, RL sharpens within the model's existing reach while SFT can expand it.

The ARC-Challenge transitions (Figure~\ref{fig:transitions_arc}) reveal a finer distinction within SFT stages.
The multimodal adaptation step (LLM Instruct$\to$MLLM Pretrain) shows a $40.0\%$ out-of-reach$\,\to\,$always-correct flow, because this stage mixes text and multimodal data, allowing the model to expand its text-task capabilities.
In contrast, the subsequent MLLM SFT step (MLLM Pretrain$\to$MLLM Instruct) shows an exact zero in the same cell.
This is expected: the MLLM instruction tuning stage trains exclusively on multimodal data and does not update the model's text-only task boundary, so no previously out-of-reach ARC-Challenge instance becomes solvable.
The RL stages (MLLM Instruct$\to$MPO, MPO$\to$GSPO) remain at zero, consistent with the MMStar results.

\subsection{Inter-Layer Similarity}
\label{app:cka}

Block-layer recursion re-executes a route $[s,e]$ and feeds the result back into layer $e{+}1$.
Whether this is a small perturbation or a large one depends on how alike the layers inside the route are to the surrounding layers.
We measure this directly using linear CKA~\citep{kornblith2019similarity}.

For every checkpoint, we run one prefill forward pass per MMStar instance with no recursion applied, mean-pool each decoder layer's output over the prefill tokens, and compute the $L \times L$ CKA matrix between layers, centering features over the $1{,}500$ instances.
The reported scalar is the mean of the strict upper triangle:
$\overline{\mathrm{CKA}} = \mathrm{mean}_{i<j}\,\mathrm{CKA}(h_i, h_j)$.
High values indicate redundancy along the depth axis, while low values indicate that every layer computes something distinct.

\begin{figure}[tbp]
\centering
\hfill
\begin{subfigure}[b]{0.44\textwidth}
    \centering
    \includegraphics[width=\textwidth]{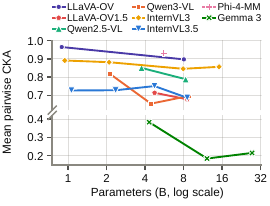}
\end{subfigure}
\begin{subfigure}[b]{0.44\textwidth}
    \centering
    \includegraphics[width=\textwidth]{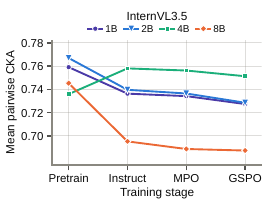}
\end{subfigure}
\hfill\null
\vspace{-1em}
\caption{\textbf{Layers become less interchangeable with scale and with post-training.}
Mean inter-layer linear CKA on MMStar, mean-pooled prefill states, no recursion applied.
\textbf{Left:} All $21$ released checkpoints against parameter count.
$\overline{\mathrm{CKA}}$ falls with scale in general, with model family as the primary separating factor.
\textbf{Right:} InternVL3.5 across its four post-training stages.
$\overline{\mathrm{CKA}}$ decreases with more post-training at 1B, 2B, and 8B; at 4B it rises after SFT and then declines slightly through MPO and GSPO.}
\label{fig:cka}
\end{figure}

Figure~\ref{fig:cka} reports two views.
Across model scale (Left), $\overline{\mathrm{CKA}}$ falls with parameter count in general, with model family being the primary separating factor.
This is consistent with Figure~\ref{fig:universal_but_inaccessible}~(Bottom): larger models are harder to help with a blindly chosen recursion route.
The CKA measurement adds something the density measurement cannot: it is taken on the unmodified forward pass, so it is a property of the representation itself and cannot be explained by the growth of $|\Rrec|$ with $L$.

Across post-training stages (Right), $\overline{\mathrm{CKA}}$ decreases with more post-training at 1B, 2B, and 8B of InternVL3.5. At 4B it rises after SFT and then declines slightly through MPO and GSPO.
Layer representations generally become more distinct as training proceeds, consistent with the model internalizing recursive function into individual layers rather than relying on repeated computation across similar layers.

\section{Alignment Analysis}
\label{app:alignment_analysis}

\subsection{\texorpdfstring{Weight-Space Comparison}{Weight-Space Comparison}}
\label{app:weightspace}

\begin{figure}[tbp]
\centering
\includegraphics[width=\textwidth]{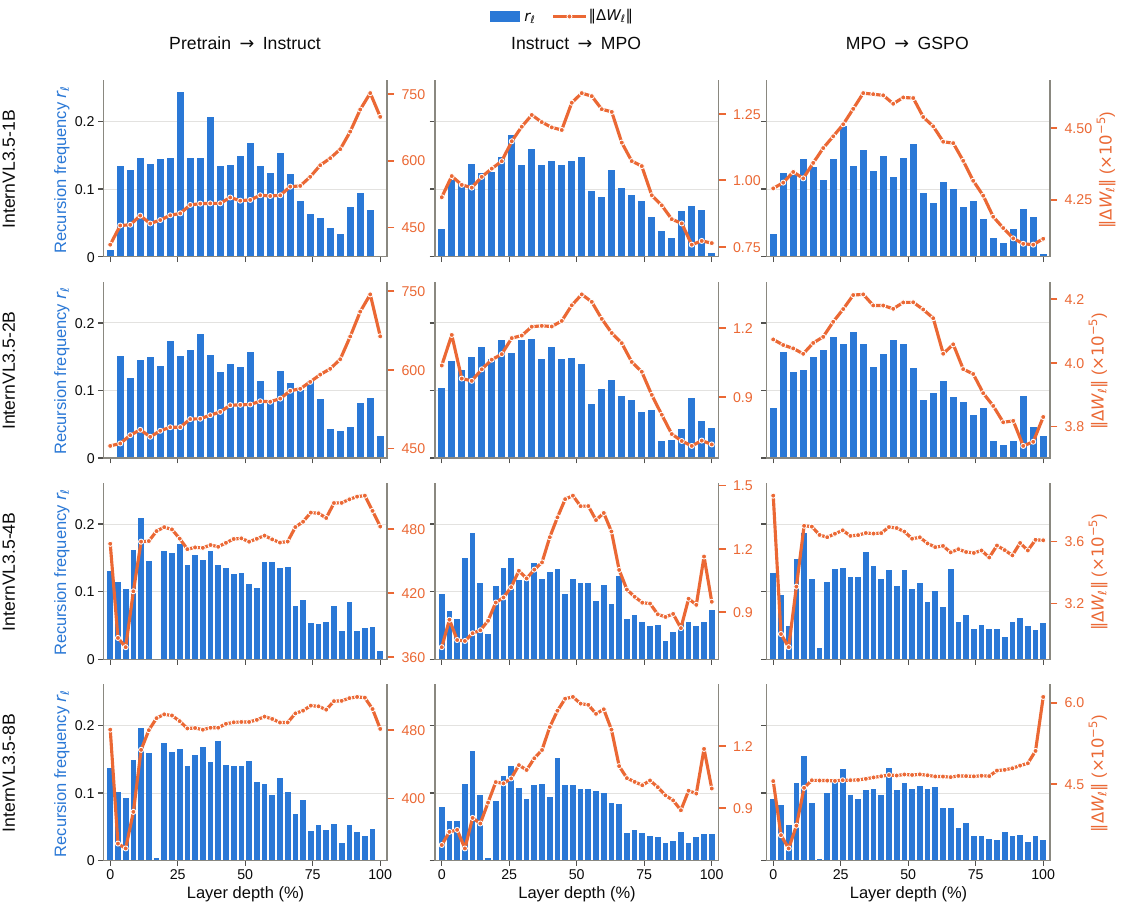}
\caption{\textbf{Per-layer weight updates and recursion layer frequency, all transitions.}
Each panel shows the per-layer weight update norm $\|\Delta W_\ell\|$ alongside the target-set recursion layer frequency $r_\ell$ for a given transition.
The SFT column shows update norms that grow toward the last layers, unlike the mid-depth peak of the RL transitions (nearly flat for MPO$\to$GSPO at 4B and 8B).}
\label{fig:weight_all}
\end{figure}

Figure~\ref{fig:weight_all} compares the per-layer weight-update norm $\|\Delta W_\ell\|$ (Frobenius norm of the weight change) with $r_\ell$, the fraction of target-set instances whose best route repeats layer $\ell$, for all available InternVL3.5 transitions.
For the RL transitions, the update norm peaks at mid-depth for Instruct$\to$MPO at every scale and for MPO$\to$GSPO at 1B and 2B, and is nearly flat for MPO$\to$GSPO at 4B and 8B.
SFT (Pretrain$\to$Instruct) updates instead grow toward the last layers, consistent with SFT's role in fixing output format and improving instruction following.
This contrast between SFT and RL update profiles agrees with the different behaviors observed in the bucket transition matrices (Appendix~\ref{app:transitions}).

Because $r_\ell$ is itself concentrated at early-to-middle depth, a mid-depth update peak alone does not show that the updates follow the target set's routes, so we show these profiles for context rather than as evidence.
They are compatible with the sparsity result of \citet{mukherjee2026reinforcement}, who show that RL updates a sparse subnetwork: our observation concerns \emph{which layers} receive the largest weight changes, not sparsity within those layers, so RL can update a sparse but large-magnitude subnetwork at mid-layers.

\subsection{Logit and Representation Alignment}
\label{app:align}

\begin{figure}[tbp]
\centering
\includegraphics[width=\textwidth]{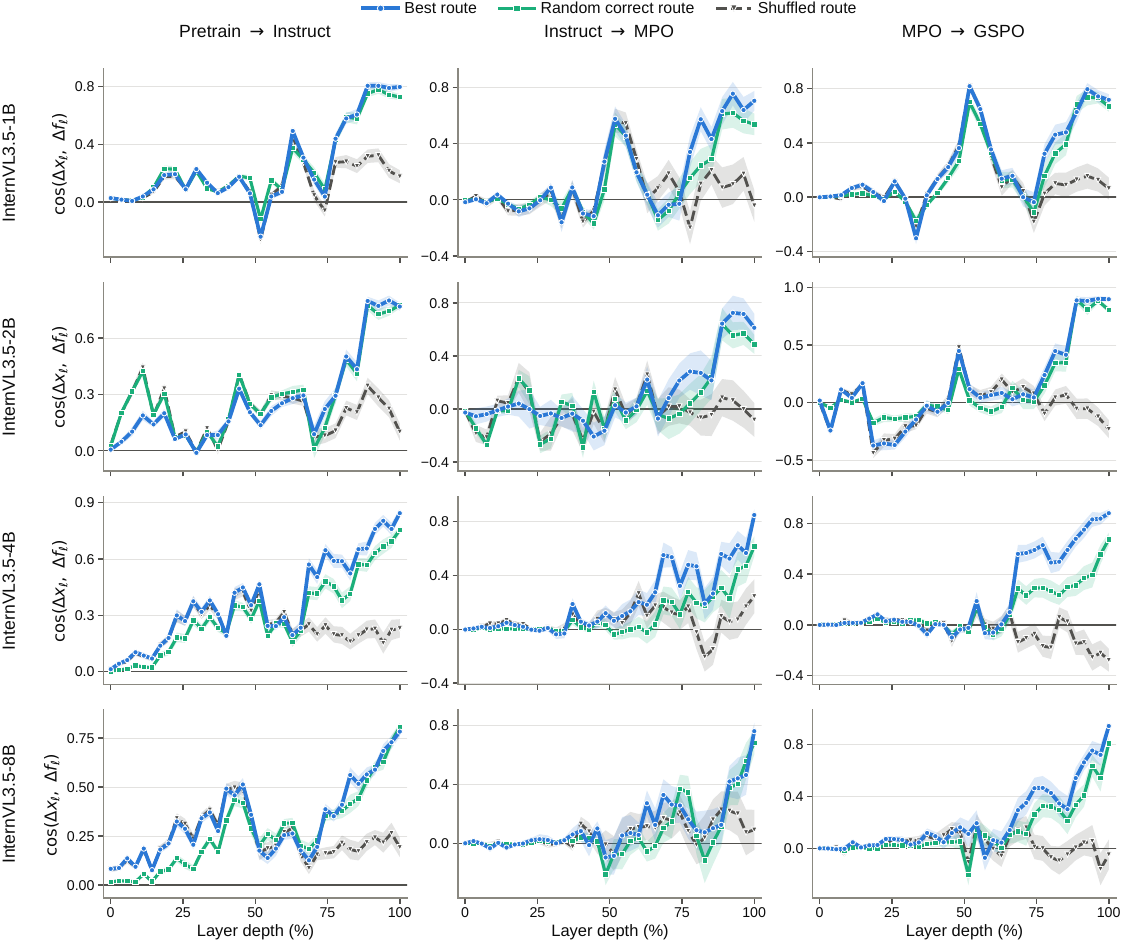}
\caption{\textbf{Logit alignment between post-training and recursion, all transitions.} Layer-wise $\cos(\Delta\bm{x}_\ell, \Delta\bm{f}_\ell)$ between the post-training logit shift and the logit shift from three recursion routes at the earlier checkpoint, on target-set instances of MMStar. Rows are InternVL3.5 scales and columns are transitions. Both correct routes align strongly at late layers and the shuffled route does not, so most of this alignment is shared error correction. Shaded bands show the standard error over instances.}
\label{fig:app_logit}
\end{figure}

\begin{figure}[tbp]
\centering
\includegraphics[width=\textwidth]{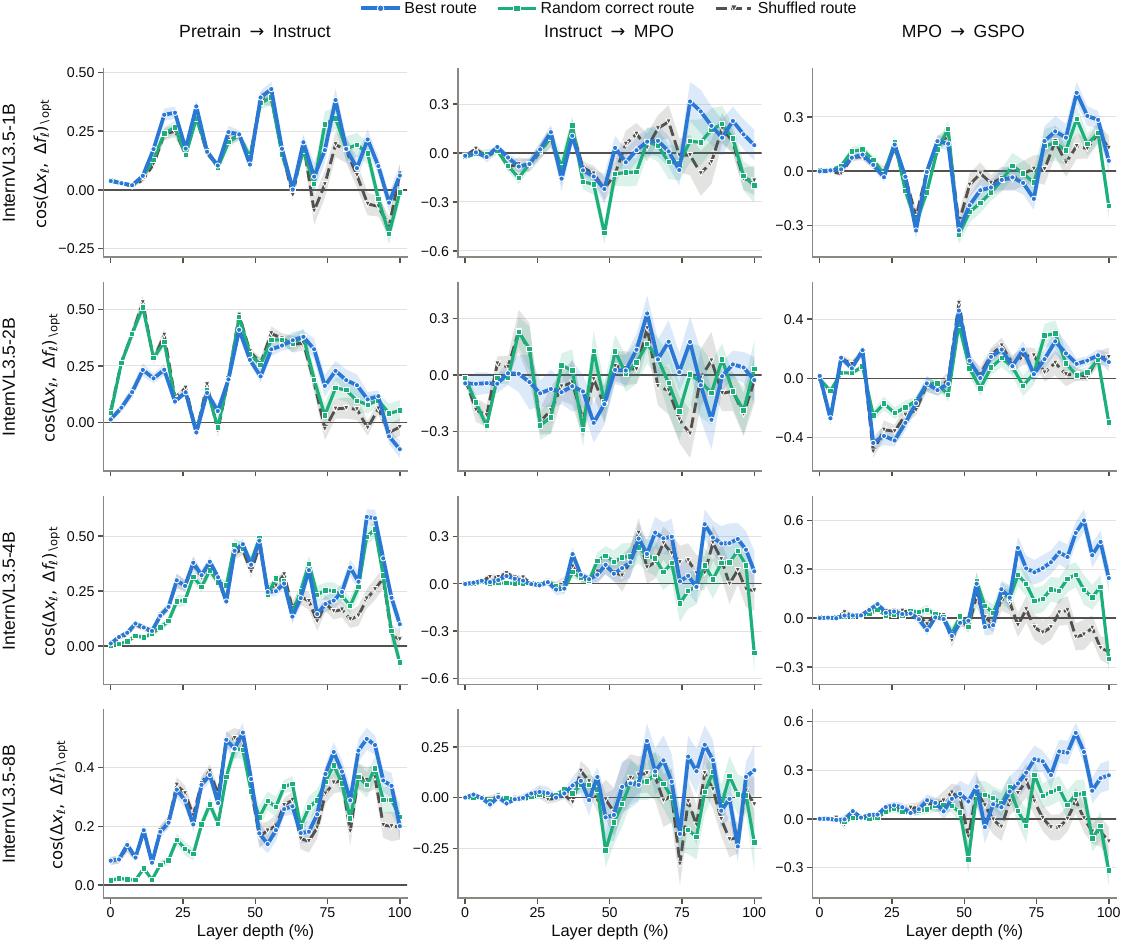}
\caption{\textbf{Logit alignment without option tokens, all transitions.} Same as Figure~\ref{fig:app_logit}, with the logits of all option tokens removed before computing the cosine. Every curve drops. For MPO$\to$GSPO at 1B, 4B, and 8B, the best route stays above the random correct route, so its alignment with post-training is not limited to the answer.}
\label{fig:app_logit_noopt}
\end{figure}

\begin{figure}[tbp]
\centering
\includegraphics[width=\textwidth]{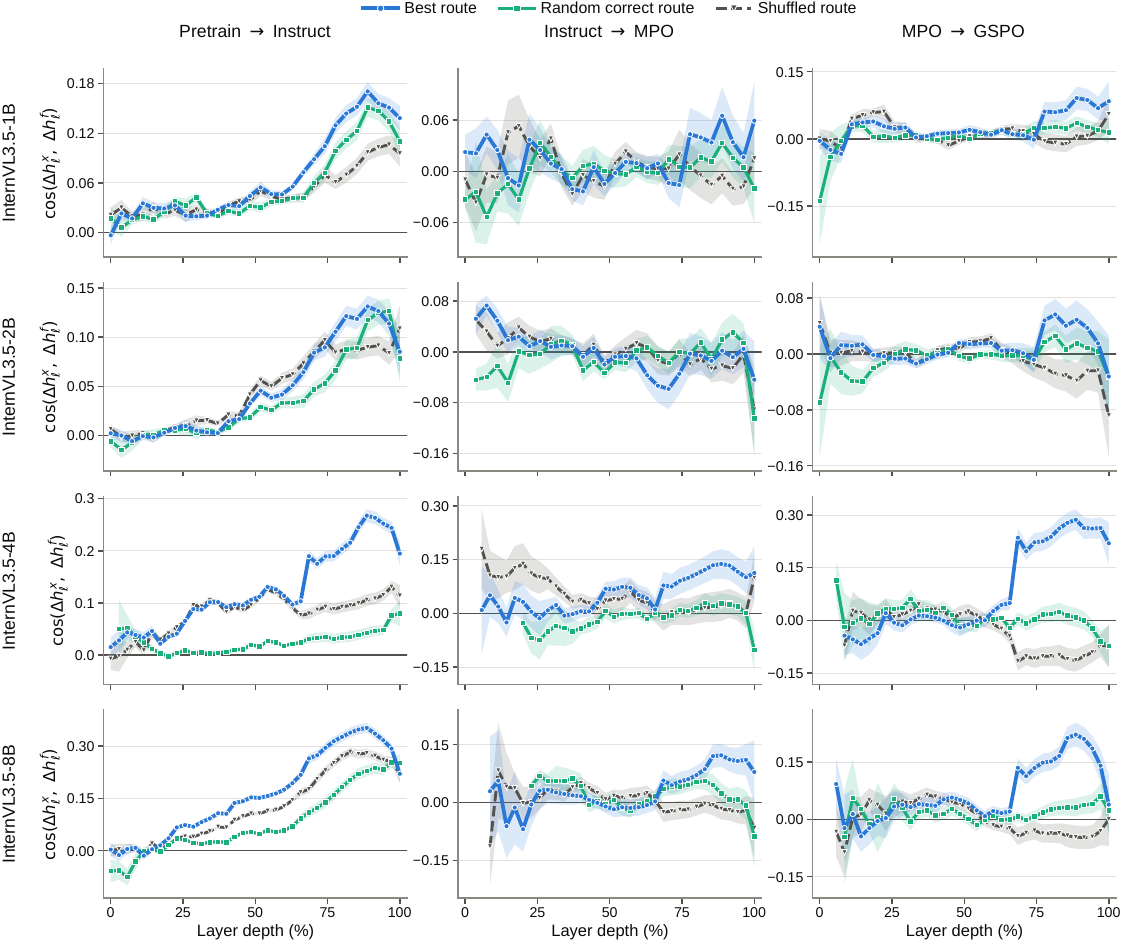}
\caption{\textbf{Hidden-state alignment between post-training and recursion, all transitions.} Layer-wise $\cos(\Delta\bm{h}^{x}_\ell, \Delta\bm{h}^{f}_\ell)$ between the post-training shift in the default hidden state and the shift from the default to the recursion hidden state at the earlier checkpoint, on target-set instances of MMStar. The best route separates from the random correct and shuffled routes at mid-to-late layers, most clearly for the RL transitions at 4B and 8B.}
\label{fig:app_hidden}
\end{figure}

Figures~\ref{fig:app_logit}, \ref{fig:app_logit_noopt}, and \ref{fig:app_hidden} repeat the three measurements of Figure~\ref{fig:recursion_and_rl} for InternVL3.5 at 1B, 2B, 4B, and 8B and for all three transitions: SFT (Pretrain$\to$Instruct), MPO (Instruct$\to$MPO), and GSPO (MPO$\to$GSPO). All panels use the target set of the transition on MMStar and the best, random correct, and shuffled routes defined in \S\ref{sec:where}.

\textbf{Logit alignment with option tokens (Figure~\ref{fig:app_logit}).} In every panel, the best and random correct routes align with post-training at late layers, often above 0.7 near the last layer. The shuffled route stays at about 0.3 or below and turns negative for several RL transitions. The best route is at or above the random correct route in most panels, but the gap is usually small. It is clearest for Instruct$\to$MPO at 2B and 4B and for MPO$\to$GSPO at 4B and 8B. With option tokens, logit alignment therefore mostly reflects shared error correction.

\textbf{Logit alignment without option tokens (Figure~\ref{fig:app_logit_noopt}).} Removing option tokens lowers every curve, and the best route separates from the random correct route. For MPO$\to$GSPO, the best route stays above the random correct route at late layers at 1B, 4B, and 8B (about 0.4 against 0.25 at 1B, 0.6 against 0.2 at 4B, and 0.5 against 0.15 at 8B), while the shuffled route stays lowest. The random correct route thus agrees with post-training mainly on the answer, whereas the best route also agrees on how the rest of the output distribution moves. The best route is also often above the random correct route at late layers for Instruct$\to$MPO and for Pretrain$\to$Instruct.

\textbf{Hidden-state alignment (Figure~\ref{fig:app_hidden}).} Hidden states separate the routes most clearly, and the separation grows with scale. At 4B and 8B, the best route aligns with post-training above both other routes at mid-to-late layers in all three transitions. It peaks at about 0.27 and 0.35 for SFT, 0.14 and 0.12 for Instruct$\to$MPO, and 0.28 and 0.22 for MPO$\to$GSPO. In the two RL transitions at these scales, the random correct route stays at or below about 0.05 and the shuffled route stays near or below zero. At 1B and 2B the RL cosines stay below about 0.1, and the best route is only slightly above the random correct route for MPO$\to$GSPO (about 0.09 against 0.03 at 1B and 0.05 against 0.02 at 2B). For SFT, all three routes rise toward late layers at 1B, 2B, and 8B, so part of the SFT alignment in hidden states is shared by any recursion route.

\textbf{Summary.} With option tokens, logit alignment is largely shared by any route that fixes the instance. Alignment specific to the best route appears once option tokens are removed and, most clearly, in hidden states. It is strongest for the RL transitions at 4B and 8B. Figure~\ref{fig:recursion_and_rl} shows InternVL3.5-4B MPO$\to$GSPO as the clearest case, and the smaller scales here show that the effect is weak at 1B and 2B.

\section{Additional Analysis}
\label{app:additional_analysis}

\subsection{Modality Asymmetry: LLM vs.\ ViT Recursion}
\label{app:modality_asymmetry}

We apply the same route enumeration to vision-encoder (ViT) blocks instead of LLM decoder layers, using the same MMStar instances.
For each model, we construct a ViT recursion family of identical structure (one contiguous route re-executed once over ViT blocks) and compute both oracle measures.

Table~\ref{tab:modality_asymmetry} reports the results.
The LLM decoder consistently provides more recursion headroom than the ViT encoder.
On Qwen2.5-VL-7B, the ViT family is \emph{larger} than the decoder family ($529 > 407$), yet its instance-level headroom is $16$ points smaller.
The asymmetry is therefore a property of where recursion is useful, not of how many actions are available.

Neither model benefits from a fixed ViT-encoder route: the task-level oracle gains are $+0.60$ and $+1.27$, comparable to the decoder but paired with much lower instance-level headroom.
Recursion capacity in a multimodal model appears better spent on the decoder, which is a concrete constraint for architectures designed to be recursive by construction.

\begin{table}[tbp]
\caption{\textbf{LLM decoder vs.\ ViT encoder recursion oracles on MMStar}.
Both families use the same enumeration strategy: one contiguous route re-executed once, giving $\frac{L(L+1)}{2}+1$ routes for a stack of depth $L$.
$\mathrm{Oracle}_{\mathrm{task}}$ is the best single fixed non-default route applied uniformly.
$\mathrm{Oracle}_{\mathrm{inst}}$ is the per-instance best. Baseline ($\route_0$) is identical for both families since neither changes weights.}
\label{tab:modality_asymmetry}
\begin{center}
\small
\setlength{\tabcolsep}{5pt}
\begin{tabular}{lccccccc}
\toprule
& & \multicolumn{3}{c}{\textbf{LLM decoder}} & \multicolumn{3}{c}{\textbf{ViT encoder}} \\
\cmidrule(lr){3-5}\cmidrule(l){6-8}
\textbf{Model} & base & $|\Rrec|$ & $\mathrm{Oracle}_{\mathrm{task}}$ & $\mathrm{Oracle}_{\mathrm{inst}}$ & $|\Rrec|$ & $\mathrm{Oracle}_{\mathrm{task}}$ & $\mathrm{Oracle}_{\mathrm{inst}}$ \\
\midrule
InternVL3.5-8B & 66.87 & 667 & $67.80$ & $97.87$ & 301 & $67.47$ & $88.07$ \\
Qwen2.5-VL-7B  & 61.87 & 407 & $62.87$ & $98.33$ & 529 & $63.14$ & $81.87$ \\
\bottomrule
\end{tabular}
\end{center}
\end{table}

\subsection{Task-Wise Depth Structure}
\label{app:task_wise}

\begin{figure}[tbp]
\centering
\hfill
\begin{subfigure}[b]{0.44\textwidth}
    \centering
    \includegraphics[width=\textwidth]{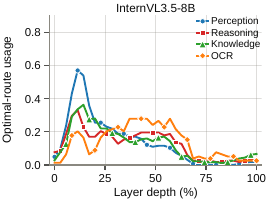}
\end{subfigure}
\begin{subfigure}[b]{0.44\textwidth}
    \centering
    \includegraphics[width=\textwidth]{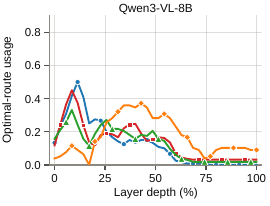}
\end{subfigure}
\hfill\null
\caption{\textbf{Recoverable errors favor early-to-middle recursion routes.}
For each in-budget instance, the curve marks the fraction of instances whose optimal route covers each layer.
Depth is normalized by $L$ so the two panels are directly comparable.
\textbf{Left:} InternVL3.5-8B.
\textbf{Right:} Qwen3-VL-8B.
Perception, reasoning, and knowledge are MMStar sub-category pairs and OCR is ChartQA-lite.}
\label{fig:optimal_route_depth}
\end{figure}

Figure~\ref{fig:optimal_route_depth} shows, for each MMStar category (perception, knowledge, reasoning) and ChartQA-lite (OCR), the distribution over which layers the best recursion route covers for in-budget instances.
For every instance that the default route answers incorrectly but some route in $\Rrec$ answers correctly, we take the correct route with the highest average log-likelihood and mark the layers its route $[s,e]$ spans.
The curve is the fraction of such instances whose optimal route covers each layer.

Both models place their usage mass early-to-middle, with peak at $10$--$20\%$ depth and near-zero mass past $75\%$ layer depth.
OCR is the one category whose mass sits consistently deeper (center of mass $45\%$ for OCR  vs.\ $25\%$ for perception on InternVL3.5-8B), matching the per-category routes used for recursion-aware post-training.

This depth ordering aligns with known layer-role structure in MLLMs~\citep{shi2026vision,yu2025multimodal}: perception errors are most often fixed by early-layer routes, reasoning errors by mid-layer routes, and OCR errors by late-layer routes.
This structure is what makes the per-category route selection in \S\ref{sec:limitation_and_recur_finetuning} principled rather than arbitrary, and it explains why no single route helps in all task categories while per-category routes can.

\section{Recursion-Aware Post-Training}
\label{app:recursion_aware}

\subsection{Implementation Details}\label{app:imple_details}

\myparagraph{Vero categories.}
Vero-600k~\citep{sarch2026vero} labels every instance with one of six abilities, which we use as the task categories throughout: STEM, Chart \& OCR, Spatial \& Action, Knowledge \& Recognition, Grounding, Counting \& Search, and Captioning \& IF\@.
The abilities map one-to-one onto the evaluation categories of Appendix~\ref{app:eval-benchmarks}.
Each category split contributes $100$k instances to the per-category runs and the single-route run of Table~\ref{tab:recurft_avg_full} trains on the full corpus.
Every instance carries a question, an image, a ground-truth answer, and a \emph{reward type} that selects its scorer.
The five non-captioning abilities are fully rule-scored while Captioning \& IF is the only ability that needs a model judge.

\myparagraph{Reward.}
The reward is the outcome of the instance's own scorer in $[0,1]$ following \citet{sarch2026vero}, with no format or length shaping term.
Rule-scored types cover exact and normalized string match (after Unicode, article, and number-word normalization), multiple choice with option-letter extraction, numeric match with a relative tolerance, unordered lists of strings or numbers, grounding (box IoU above $0.5$), clicking (predicted point inside the target box), and web actions (action type plus its arguments).
The Captioning \& IF ability uses three types: rule-based instruction following, scored as the fraction of the instance's constraints that the response satisfies; caption quality, scored by an external Qwen3-32B judge that sees the question, the response, and the reference answer and returns a $1$--$10$ score rescaled to $[0,1]$ and their weighted combination with equal weight on the two parts.
The same scorers produce the held-out validation reward used for checkpoint selection.

\myparagraph{GSPO objective.}
We follow GSPO~\citep{zheng2025gspo} without modification.
For each prompt $x$ we draw a group of $G$ rollouts $\{y_i\}$ from the current policy and centre their rewards within the group,
\begin{equation}
A_i \;=\; \frac{R(x,y_i) - \operatorname{mean}_j R(x,y_j)}{\operatorname{std}_j R(x,y_j)},
\end{equation}
so the group itself is the baseline and no value network is needed.
The importance ratio is taken at the \emph{sequence} level and length-normalized,
\begin{equation}
s_i \;=\; \Bigl(\frac{\pi_\theta(y_i \mid x)}{\pi_{\theta_{\mathrm{old}}}(y_i \mid x)}\Bigr)^{1/|y_i|},
\qquad
\mathcal{L} \;=\; -\,\mathbb{E}\Bigl[\tfrac{1}{G}\textstyle\sum_i \min\bigl(s_i A_i,\; \mathrm{clip}(s_i, 1-\varepsilon_{\text{low}}, 1+\varepsilon_{\text{high}})\,A_i\bigr)\Bigr],
\end{equation}
which keeps one ratio per response rather than one per token and is why the clipping range is narrow (Table~\ref{tab:gspo_hparams}).
There is no reference model, no KL penalty, and no entropy bonus.
Recursion-aware training changes only the forward pass: rollouts and the policy update both run through the fixed route $\route_{s,e}$, so $\pi_\theta$ is the recursive policy on both sides of the ratio and the update stays on-policy.
The baseline run is the same loop with the default route $\route_0$.

\subsection{Training Hyperparameters}
\label{app:hyperparameter}

Table~\ref{tab:gspo_hparams} lists the GSPO training hyperparameters used for both standard and recursion-aware post-training.
All settings are shared between the two regimes.
The only difference is the addition of a fixed recursion route to the training forward pass.

\begin{table}[h]
\caption{\textbf{GSPO training hyperparameters.}}
\label{tab:gspo_hparams}
\centering
\small
\begin{tabular}{ll}
\toprule
\textbf{Hyperparameter} & \textbf{Value} \\
\midrule
Trainable parameters              & Full-parameter in LLM (ViT frozen) \\
\midrule
Optimizer                         & AdamW ($\beta=0.9,0.999$)\\
Weight decay                       & 0  \\
Learning rate                     & \{$1\times10^{-6}$, $1\times10^{-5}$\} \\
LR schedule                       & Constant\\
Clip lower ($\varepsilon_{\text{low}}$)  & 0.0003 \\
Clip upper ($\varepsilon_{\text{high}}$) & 0.0004 \\
KL coefficient                    & 0\\
\midrule
Rollouts per prompt ($G$)         & 8 \\
PPO mini-batch size               & 128 \\
Max new tokens                    & 64 (short answer) / 512 (captioning \& IF, average) \\
Context length                    & 4096 \\
Epochs                            & 1 \\
Reward                            & Vero rule scorer + Qwen3-32B judge for captioning \& IF \\
\bottomrule
\end{tabular}
\end{table}

\subsection{Held-Out Evaluation Benchmarks}
\label{app:eval-benchmarks}

Table~\ref{tab:eval_benchmarks} lists the benchmark suite for each category.
No instance from any benchmark below participates in the $2$k Vero-600k subset used for route selection, and all benchmarks are drawn from sources disjoint from the Vero-600k training splits.
Each category is scored as the average over its own benchmarks.

\begin{table}[h]
\caption{\textbf{Evaluation benchmarks per Vero category.}}
\label{tab:eval_benchmarks}
\begin{center}
\small
\begin{tabular}{l c p{0.62\textwidth}}
\toprule
\textbf{Category} & \textbf{\#} & \textbf{Benchmarks} \\
\midrule
STEM & 4 &
MathVision~\citep{wang2024mathvision},
MathVista~\citep{lu2024mathvista},
MMMU-val~\citep{yue2024mmmu},
VisualPuzzles~\citep{song2025visualpuzzles} \\
\addlinespace[2pt]
Chart \& OCR & 5 &
CharXiv-reasoning~\citep{wang2024charxiv},
ChartMuseum~\citep{tang2026chartmuseum},
InfographicVQA~\citep{mathew2022infographicvqa},
OCRBench~\citep{liu2024ocrbench},
DocVQA-val~\citep{mathew2021docvqa} \\
\addlinespace[2pt]
Spatial \& Action & 5 &
BLINK~\citep{fu2024blink},
EmbSpatial-Bench~\citep{du2024embspatial},
CV-Bench~\citep{tong2024cambrian},
MMSI-Bench~\citep{yang2026mmsi},
VLMsAreBlind~\citep{rahmanzadehgervi2024vlmsblind} \\
\addlinespace[2pt]
Knowledge \& Recognition & 6 &
SimpleVQA-en~\citep{cheng2025simplevqa},
FVQA~\citep{wu2025mmsearchr1},
MM-Vet~v2~\citep{yu2024mmvetv2},
MMBench-en-dev~\citep{liu2024mmbench},
SEED-Bench~\citep{li2024seedbench},
POPE~\citep{li2023pope} \\
\addlinespace[2pt]
Grounding, Counting \& Search & 5 &
CountBenchQA~\citep{beyer2024paligemma},
CountQA~\citep{tamarapalli2025countqa},
V*Bench~\citep{wu2024vstar},
ScreenSpot~\citep{cheng2024seeclick},
HR-Bench-4k~\citep{wang2025hrbench} \\
\addlinespace[2pt]
Captioning \& IF & 3 &
MM-MT-Bench~\citep{agrawal2024pixtral},
MIA-Bench~\citep{qian2024miabench},
MM-IFEval~\citep{ding2025mmifeval} \\
\midrule
Total & 28 & \\
\bottomrule
\end{tabular}
\end{center}
\end{table}

\subsection{Route Utility Heatmap}
\label{app:vero_heatmap}

\begin{figure}[tbp]
\centering
\includegraphics[width=\textwidth]{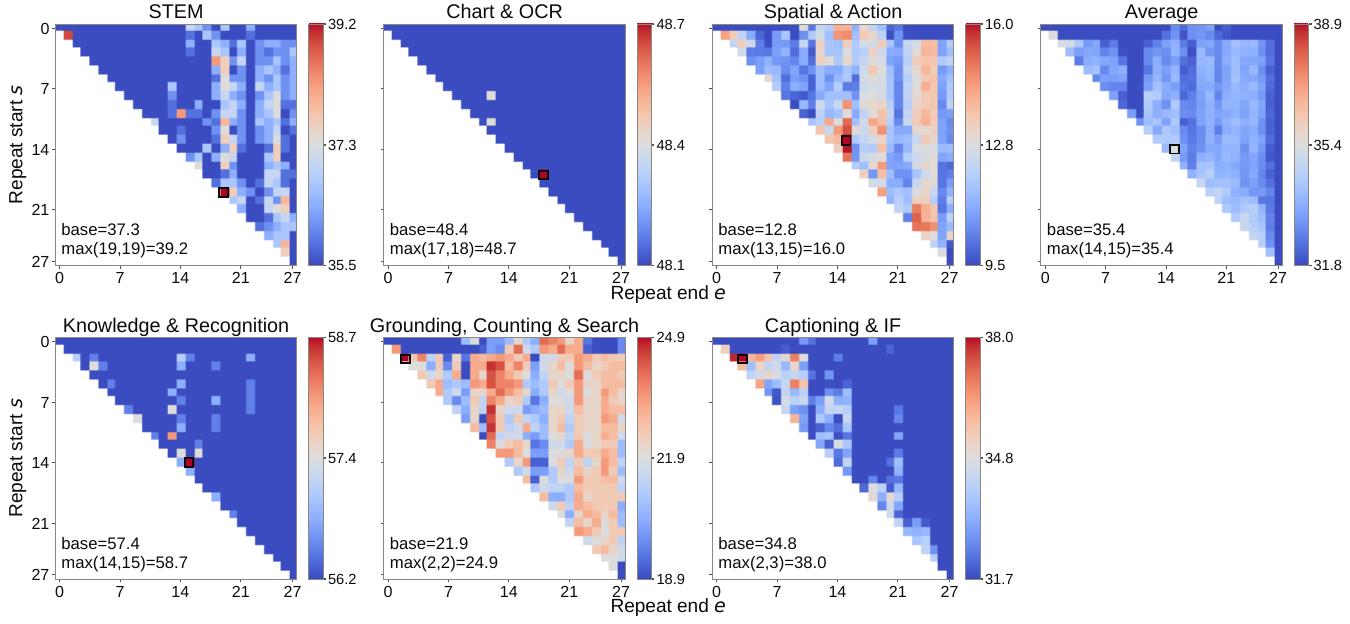}
\caption{\textbf{Per-category route utility heatmaps on Vero-600k subset} (InternVL3.5-2B, $2$k instances).
Each cell $(s,e)$ shows the accuracy of route $\route_{s,e}$.
The baseline accuracy and the top-1 route are annotated per panel.
Per-category structure is clearly visible, while no single route improves accuracy in Average.}
\label{fig:vero_heatmap}
\end{figure}

Figure~\ref{fig:vero_heatmap} shows the per-category route utility heatmaps on a $2$k-instance, validation subset of Vero-600k with InternVL3.5-2B.
Each cell $(s,e)$ shows the accuracy of recursion route $\route_{s,e}$ for instances of a given category.

The per-category panels reveal clear depth structure: perception and grounding tasks favor early-layer routes, spatial and knowledge tasks favor mid-layer routes, and STEM tasks favor a narrow band around layer $19$.
The averaged heatmap has no improving route, confirming that per-category structure is invisible in aggregate.
These heatmaps are the basis for the top-1 per-category route selection used in recursion-aware post-training.

\subsection{Generalization to Other Models}
\label{app:generalize_rec_post_training}

Table~\ref{tab:recurft-extra} applies the protocol of Table~\ref{tab:recurft} to three more backbones: InternVL3.5-4B, Qwen2.5VL-3B-Instruct, and Qwen3VL-2B-Instruct.
For each backbone, we build its own route utility map on the same $2$k Vero-600k subset, take the top-1 route per category, train GSPO on $100$k instances per category, and evaluate on the held-out benchmarks of Appendix~\ref{app:eval-benchmarks}.
The selected routes differ across backbones, so what transfers is the selection procedure rather than a fixed set of routes.

Recursion-aware GSPO outperforms standard GSPO in $14$ of the $18$ backbone--category cells.
It wins five of six categories on InternVL3.5-4B and Qwen2.5VL-3B, as on InternVL3.5-2B, and four of six on Qwen3VL-2B.
The largest gains are on Captioning \& IF for InternVL3.5-4B ($+3.27$) and Qwen3VL-2B ($+4.62$), and on STEM for Qwen2.5VL-3B ($+1.52$).
Knowledge \& Recognition is again the exception, with standard GSPO ahead on all three backbones by $0.24$ to $1.63$ points, consistent with the main result.
The only other loss is Chart \& OCR on Qwen3VL-2B ($-0.89$), and the Chart \& OCR gain on Qwen2.5VL-3B ($+0.08$) is within one standard error.
As on InternVL3.5-2B, applying the selected route without training falls below the untrained baseline in $15$ of the $18$ cells, so the gains come from training through the route rather than from the added depth.

\begin{table}[tbp]
\caption{\textbf{Recursion-aware post-training on additional backbones.}
Same protocol as Table~\ref{tab:recurft}.
\emph{Route}: top-1 per-category route on $2$k training subset.
\emph{Rec.\ Baseline}: recursion route applied at inference without training.
\emph{Rec.\ GSPO}: recursion-aware post-training (mean $\pm$ standard error over $3$ seeds).
Each cell averages over that category's held-out benchmarks.
Best accuracy per row in bold.}
\label{tab:recurft-extra}
\begin{center}
\small
\begin{tabular}{l|c|cc|cc}
\toprule
\textbf{Category} & \textbf{Route}
  & \textbf{Baseline} & \textbf{Rec.\ Baseline}
  & \textbf{GSPO} & \textbf{Rec.\ GSPO} \\
\midrule
\multicolumn{6}{l}{\textit{InternVL3.5-4B}} \\
\midrule
STEM                          & (15,30) & 47.59 & 46.02 & $47.71_{\pm0.23}$ & $\textbf{48.30}_{\pm0.17}$ \\
Chart \& OCR                  & (11,14) & \textbf{61.20} & 60.54 & $60.53_{\pm0.24}$ & $61.06_{\pm0.29}$ \\
Spatial \& Action             & (10,15) & 53.70 & 51.55 & $54.08_{\pm0.55}$ & $\textbf{55.91}_{\pm0.61}$ \\
Knowledge \& Recognition      & (17,20) & 62.09 & 62.23 & $\textbf{62.32}_{\pm0.10}$ & $62.08_{\pm0.12}$ \\
Grounding, Counting \& Search & (13,19) & 60.11 & 59.09 & $60.58_{\pm0.09}$ & $\textbf{60.92}_{\pm0.13}$ \\
Captioning \& IF              & (11,12) & 66.93 & 65.82 & $70.57_{\pm0.39}$ & $\textbf{73.84}_{\pm0.45}$ \\
\midrule
\multicolumn{6}{l}{\textit{Qwen2.5VL-3B-Instruct}} \\
\midrule
STEM                          & (16,24) & 40.83 & 41.04 & $40.77_{\pm0.19}$ & $\textbf{42.29}_{\pm0.21}$ \\
Chart \& OCR                  & (20,24) & 59.88 & 59.36 & $ 60.10_{\pm0.32}$ & $\textbf{60.18}_{\pm0.35}$ \\
Spatial \& Action             & (12,14) & 48.31 & 46.32 & $49.08_{\pm0.53}$ & $\textbf{49.89}_{\pm0.49}$ \\
Knowledge \& Recognition      & (13,13) &  62.42 & 61.38 & $\textbf{62.99}_{\pm0.17}$ & $62.69_{\pm0.21}$ \\
Grounding, Counting \& Search & (20,26) &  47.91 & 47.27 & $49.60_{\pm0.19}$ & $\textbf{50.37}_{\pm0.15}$ \\
Captioning \& IF              & (8,11) & 59.83 &  58.10 & $60.35_{\pm0.37}$ & $\textbf{61.84}_{\pm0.38}$ \\
\midrule
\multicolumn{6}{l}{\textit{Qwen3VL-2B-Instruct}} \\
\midrule
STEM                          & (2,15) & 35.43 & 33.87 & $35.29_{\pm0.23}$ & $\textbf{36.12}_{\pm0.29}$ \\
Chart \& OCR                  & (19,19) & 58.09 & 57.71 & $\textbf{58.40}_{\pm0.36}$ & $57.51_{\pm0.29}$ \\
Spatial \& Action             & (12,15) & 52.13 & 53.39 & $53.57_{\pm0.41}$ & $\textbf{54.60}_{\pm0.37}$ \\
Knowledge \& Recognition      & (14,16) & 60.98 & 59.95 & $\textbf{61.92}_{\pm0.19}$ & $60.29_{\pm0.13}$ \\
Grounding, Counting \& Search & (13,13) & 50.38 & 48.61 & $50.71_{\pm0.08}$ & $\textbf{52.36}_{\pm0.13}$ \\
Captioning \& IF              & (5,9) & 63.53 & 56.71 & $64.27_{\pm0.29}$ & $\textbf{68.89}_{\pm0.35}$ \\
\bottomrule
\end{tabular}
\end{center}
\end{table}

\subsection{Extra Results}
\label{app:full-results}

Table~\ref{tab:recurft_percategory_full} expands the per-category results of Table~\ref{tab:recurft} to every individual benchmark and Table~\ref{tab:recurft_avg_full} reports an additional average-route experiment. In all results, \emph{Baseline} is the released InternVL3.5-2B on its default route $\route_0$, \emph{Rec.\ Baseline} applies the recursion route at inference without training, \emph{GSPO} is standard GSPO on identical data and schedule, and \emph{Rec.\ GSPO} is our recursion-aware GSPO\@.

\myparagraph{Per-category run.}
Table~\ref{tab:recurft_percategory_full} reports the full benchmark breakdown for the six independent per-category checkpoints.
Each checkpoint is trained on one $100$k Vero-600k category split through that category's top-1 route and evaluated only on its own category's held-out benchmarks.
The route in each category header is the recursion block baked into that particular checkpoint's training forward pass, and no single model produces the whole column.
Rec.\ GSPO outperforms Standard GSPO on 5 of 6 categories, with the largest gains on Captioning \& IF ($+3.12$), Spatial \& Action ($+2.39$), and STEM ($+1.88$).
The one exception is Knowledge \& Recognition, where Standard GSPO leads by $+0.67$.

\myparagraph{Average-route run.}
Table~\ref{tab:recurft_avg_full} reports results for a single checkpoint trained on the full $600$k corpus through the average top-1 route $\route_{14,15}$ and evaluated on all $28$ benchmarks.
This is the directly comparable setting to a one-model-for-everything recipe.
Standard GSPO outperforms Rec.\ GSPO on average ($54.07$ vs.\ $53.33$), with the gap concentrated in Grounding, Counting \& Search ($-4.25$) and Captioning \& IF ($-1.51$).
This is consistent with the finding that no single route improves all categories (Figure~\ref{fig:vero_heatmap}): the average top-1 route $\route_{14,15}$ benefits mid-layer tasks (Spatial \& Action: $+1.86$, Chart \& OCR: $+0.48$) but hurts categories whose optimal routes lie at different depths.

\begin{table}[tbp]
\caption{\textbf{Per-benchmark results, per-category run} (InternVL3.5-2B, $L{=}28$).
Six independent checkpoints, one per Vero category.
Each is trained on that category's $100$k split through the category top-1 route and evaluated only on that category's held-out benchmarks. Best accuracy per row in bold.}
\label{tab:recurft_percategory_full}
\vspace{-1em}
\begin{center}
\small
\begin{tabular}{lcc|cc}
\toprule
 & \multicolumn{2}{c|}{\textbf{No post-training}} & \multicolumn{2}{c}{\textbf{Post-trained}} \\
\cmidrule(lr){2-3}\cmidrule(lr){4-5}
\textbf{Benchmark} & \textbf{Baseline} & \textbf{Rec.\ Baseline}
  & \textbf{GSPO} & \textbf{Rec.\ GSPO} \\
\midrule
\multicolumn{5}{l}{\textbf{STEM} \quad (route $\route_{19,19}$)} \\
\quad MathVision                & 19.37 & 18.71 & 20.39 & \textbf{26.64} \\
\quad MathVista                 & 60.00 & 59.00 & \textbf{60.90} & \textbf{60.90} \\
\quad MMMU-val                  & 47.18 & 47.84 & 47.67 & \textbf{48.44} \\
\quad VisualPuzzles             & 26.37 & 26.20 & 27.08 & \textbf{27.57} \\
\avgrow
\quad \textit{Category Avg}     & 38.23 & 37.94 & 39.01 & \textbf{40.89} \\
\midrule
\multicolumn{5}{l}{\textbf{Chart \& OCR} \quad (route $\route_{17,18}$)} \\
\quad CharXiv$_{Reason}$        & 28.80 & 28.00 & 31.50 & \textbf{33.90} \\
\quad ChartMuseum               & 17.80 & 17.60 & 18.30 & \textbf{20.30} \\
\quad InfographicVQA            & \textbf{63.49} & 62.60 & 63.13 & 62.98 \\
\quad OCRBench                  & 79.60 & 79.20 & \textbf{79.80} & 79.00 \\
\quad DocVQA-val                & 88.18 & 88.26 & \textbf{88.43} & \textbf{88.43} \\
\avgrow
\quad \textit{Category Avg}     & 55.57 & 55.13 & 56.23 & \textbf{56.92} \\
\midrule
\multicolumn{5}{l}{\textbf{Spatial \& Action} \quad (route $\route_{13,15}$)} \\
\quad BLINK                     & 49.04 & 51.66 & 48.53 & \textbf{51.88} \\
\quad EmbSpatial                & 59.42 & 62.01 & 60.71 & \textbf{62.88} \\
\quad CV-Bench                  & 71.53 & 72.55 & 72.86 & \textbf{75.44} \\
\quad MMSI-Bench                & 25.00 & \textbf{25.90} & 25.20 & 25.60 \\
\quad VLMsAreBlind              & 32.40 & 36.07 & 38.54 & \textbf{42.07} \\
\avgrow
\quad \textit{Category Avg}     & 47.48 & 49.64 & 49.18 & \textbf{51.57} \\
\midrule
\multicolumn{5}{l}{\textbf{Knowledge \& Recognition} \quad (route $\route_{14,15}$)} \\
\quad SimpleVQA$_{En}$          & 36.82 & 35.74 & \textbf{37.51} & 36.33 \\
\quad FVQA                      & 14.94 & 13.67 & \textbf{15.06} & 13.78 \\
\quad MM-Vet v2                 & 65.34 & 64.31 & \textbf{66.09} & 64.76 \\
\quad MMBench-en-dev            & 77.75 & 77.66 & 77.75 & \textbf{77.84} \\
\quad SEED-Bench                & 71.50 & 70.39 & \textbf{70.09} & 69.86 \\
\quad POPE                      & 87.70 & 86.77 & \textbf{88.80} & 88.74 \\
\avgrow
\quad \textit{Category Avg}     & 59.01 & 58.09 & \textbf{59.22} & 58.55 \\
\midrule
\multicolumn{5}{l}{\textbf{Grounding, Counting \& Search} \quad (route $\route_{2,2}$)} \\
\quad CountBenchQA              & 68.02 & 69.25 & 72.10 & \textbf{73.73} \\
\quad CountQA                   & 15.39 & 15.19 & 15.12 & \textbf{16.23} \\
\quad VStarBench                & 68.57 & 66.16 & \textbf{70.32} & 69.89 \\
\quad ScreenSpot                & 55.87 & 53.29 & 61.56 & \textbf{63.99} \\
\quad HR-Bench 4k               & 48.12 & 48.88 & 47.88 & \textbf{48.75} \\
\avgrow
\quad \textit{Category Avg}     & 51.19 & 50.55 & 53.40 & \textbf{54.52} \\
\midrule
\multicolumn{5}{l}{\textbf{Captioning \& IF} \quad (route $\route_{2,3}$)} \\
\quad MM-MT-Bench               & 44.63 & 44.05 & 46.36 & \textbf{48.59} \\
\quad MIA-Bench                 & 81.02 & 80.30 & 81.75 & \textbf{87.80} \\
\quad MM-IFEval                 & 54.63 & 53.58 & 62.63 & \textbf{63.71} \\
\avgrow
\quad \textit{Category Avg}     & 60.09 & 59.31 & 63.58 & \textbf{66.70} \\
\bottomrule
\end{tabular}
\end{center}
\vspace{-1em}
\end{table}

\begin{table}[tbp]
\caption{\textbf{Per-category results, average-route run} (InternVL3.5-2B, $L{=}28$).
A single checkpoint trained on the full Vero-600k corpus through route $\route_{14,15}$ and evaluated on all $28$ held-out benchmarks. Standard GSPO is also trained on full Vero-600k corpus with default route $\route_0$.
Column definitions follow Table~\ref{tab:recurft_percategory_full}.}
\label{tab:recurft_avg_full}
\begin{center}
\small
\begin{tabular}{lcc|cc}
\toprule
 & \multicolumn{2}{c|}{\textbf{No post-training}} & \multicolumn{2}{c}{\textbf{Post-trained}} \\
\cmidrule(lr){2-3}\cmidrule(lr){4-5}
\textbf{Category} & \textbf{Baseline} & \textbf{Rec.\ Baseline}
  & \textbf{GSPO} & \textbf{Rec.\ GSPO} \\
\midrule
STEM                           & 38.23 & 39.66 & \textbf{40.58} & 40.22 \\
Chart \& OCR                   & 55.57 & 55.03 & 55.54 & \textbf{56.02} \\
Spatial \& Action              & 47.48 & 48.20 & 49.04 & \textbf{50.90} \\
Knowledge \& Recognition       & 59.01 & 58.09 & \textbf{60.57} & 59.94 \\
Grounding, Counting \& Search  & 51.19 & 48.06 & \textbf{53.63} & 49.38 \\
Captioning \& IF               & 60.09 & 59.94 & \textbf{65.04} & 63.53 \\
\midrule
\avgrow
\textbf{Overall Avg (28)}     & 52.09 & 51.55 & \textbf{54.07} & 53.33 \\
\bottomrule
\end{tabular}
\end{center}
\end{table}

\subsection{Ablations}
\label{app:recurft-ablations}

Table~\ref{tab:recurft_ablations} reports ablations for recursion-aware post-training.
All runs use InternVL3.5-2B on the STEM category (100k instances) with identical trainable parameters.

\myparagraph{(a) Compute and hyperparameter controls.}
Standard GSPO is robust to learning rate: the gap between LR=$1{\times}10^{-5}$ and $1{\times}10^{-6}$ is only $0.22$ points.
Rec.\ GSPO shows a larger sensitivity ($0.79$ points), likely because the recursion block requires stronger updates to adapt to the recursive forward route.
Doubling the training time of Standard GSPO (2 epochs) yields only $+0.21$ over the 1-epoch baseline and still falls $1.67$ points below Rec.\ GSPO at $1.06\times$ wall-clock cost.
The gain from Rec.\ GSPO is therefore not a compute effect but an inductive bias provided by the explicit recursion block.

\myparagraph{(b) Route selection within STEM.}
The improvement depends strongly on which route is chosen.
The Top-1 route ($\route_{19,19}$) gains $+1.88$ over Standard GSPO.
Top-3 ($\route_{10,14}$) remains positive at $+0.58$, while Top-2 ($\route_{1,1}$) falls slightly below Standard GSPO ($-0.30$).
The underperformance of Top-2 is likely due to the small sample size used for route selection: only $333$ instances from the Vero utility map cover the STEM category, so the ranking among nearby routes is noisy.
A larger selection set would more reliably identify the useful depth band.
Nonetheless, both Top-2 and Top-3 outperform the untrained baseline, indicating that these routes are not harmful to training.
In contrast, a random route ($\route_{6,12}$) degrades accuracy by $-7.56$ points, falling well below the untrained baseline.
This confirms that the depth placement of the recursion block is critical rather than the additional computation alone.
Training time scales with block size: $1.06\times$ for single-layer routes, $1.23\times$ for a 5-layer block, and $1.31\times$ for the 7-layer random route.

\myparagraph{(c) Cross-category route transfer.}
We apply the Top-1 routes from Chart \& OCR ($\route_{17,18}$) and Spatial \& Action ($\route_{13,15}$) to STEM training.
Neither outperforms Standard GSPO ($-0.55$ and $-0.41$), though both remain above the untrained baseline.
These routes are not harmful to training but lack the specialization of the STEM Top-1 route, which targets the depth band most relevant to mathematical and scientific reasoning.
This reinforces the per-ability depth structure observed in Figure~\ref{fig:vero_heatmap} and the finding that no single route improves all task categories (Table~\ref{tab:recurft_avg_full}).

\begin{table}[tbp]
\caption{\textbf{Recursion-aware post-training ablations.}
InternVL3.5-2B trained on the STEM category of Vero-600k (100k instances), evaluated as the average over STEM benchmarks.
$\Delta$ and \emph{Train time} are both relative to Standard GSPO (LR=$1{\times}10^{-5}$, 1 epoch).
Best result in bold.}
\label{tab:recurft_ablations}
\begin{center}
\small
\begin{tabular}{lcccc}
\toprule
\textbf{Method} & \textbf{Route} & \textbf{STEM} & \textbf{$\Delta$} & \textbf{Train time} \\
\midrule
\multicolumn{5}{l}{\textit{(a) Compute and hyperparameter controls}} \\
Baseline (no training)                  & $\route_0$       & 38.23 & ---   & --- \\
Standard GSPO (LR=$1{\times}10^{-5}$)  & $\route_0$       & 39.01 & 0.00  & $1.00\times$ \\
Standard GSPO (LR=$1{\times}10^{-6}$)  & $\route_0$       & 38.79 & $-0.22$ & $1.00\times$ \\
Standard GSPO (LR=$1{\times}10^{-5}$, 2 epochs)               & $\route_0$       & 39.22 & $+0.21$ & $2.00\times$ \\
Rec.\ GSPO (LR=$1{\times}10^{-5}$, ours) & $\route_{19,19}$ & \textbf{40.89} & $+1.88$ & $1.06\times$ \\
Rec.\ GSPO (LR=$1{\times}10^{-6}$)    & $\route_{19,19}$ & 40.10 & $+1.09$ & $1.06\times$ \\
\midrule
\multicolumn{5}{l}{\textit{(b) Route selection within STEM}} \\
Rec.\ GSPO, STEM Top-2                & $\route_{1,1}$   & 38.71 & $-0.30$ & $1.06\times$ \\
Rec.\ GSPO, STEM Top-3                & $\route_{10,14}$ & 39.59 & $+0.58$ & $1.23\times$ \\
Rec.\ GSPO, Random route              & $\route_{6,12}$  & 31.45 & $-7.56$ & $1.31\times$ \\
\midrule
\multicolumn{5}{l}{\textit{(c) Cross-category route transfer to STEM}} \\
Rec.\ GSPO, Chart \& OCR Top-1        & $\route_{17,18}$ & 38.46 & $-0.55$ & $1.09\times$ \\
Rec.\ GSPO, Spatial \& Action Top-1   & $\route_{13,15}$ & 38.60 & $-0.41$ & $1.14\times$ \\
\bottomrule
\end{tabular}
\end{center}
\end{table}

\end{document}